\documentclass[10pt,journal,compsoc]{IEEEtran}
\usepackage{amsmath,amssymb,amsfonts,array,booktabs,multirow,makecell,graphicx,url,textcomp}
\usepackage[nocompress]{cite}
\usepackage{stfloats,placeins}
\usepackage[hidelinks]{hyperref}
\makeatletter
\renewcommand{\@IEEEfigurecaptionsepspace}{\vskip 2pt\relax}
\newcommand{\figurecaptype}{\def\@captype{figure}}
\makeatother
\newcommand{\vtc}{\textsc{VTC}}
\newcommand{\R}{\mathbb{R}}
\newcommand{\eps}{\varepsilon}
\newcommand{\missing}{\textemdash}
\newcommand{\paperimage}[2]{\IfFileExists{#1}{\includegraphics[width=#2]{#1}}{\fbox{\parbox[c][35mm][c]{0.92\linewidth}{\centering Draft artwork: \texttt{\detokenize{#1}}}}}}
\begin{document}
	\title{Beyond Similarity: Rethinking Temporal Modeling for AI-Generated Video Detection} 
	\author{Wei~Shang, Zhiyuan~Li, Jincheng~Huang, Dongliang~Zhu, and Shengfeng~He, \textit{Senior Member, IEEE}%
		\IEEEcompsocitemizethanks{
			\IEEEcompsocthanksitem W. Shang, Z. Li, J. Huang, D. Zhu, and S. He are with the School of Computing and Information Systems, Singapore Management University, Singapore (e-mail: weishang@smu.edu.sg; zhiyuanli@smu.edu.sg; jchuang@smu.edu.sg; dlzhu@smu.edu.sg; shengfenghe@smu.edu.sg).}
	}
	\markboth{IEEE Transactions on Pattern Analysis and Machine Intelligence}%
	{Shang \MakeLowercase{\textit{et al.}}: Beyond Similarity: Rethinking Temporal Modeling for AI-Generated Video Detection}

	\IEEEtitleabstractindextext{
		\begin{abstract}
			As video generation models produce increasingly realistic frames, temporal relationships provide important forensic evidence beyond individual-frame appearance. Existing temporal detectors primarily characterize feature variations and similarities across frames, overlooking an important distinction: a strong visual match does not necessarily establish distinctive or self-consistent correspondence.
			We reveal a counterintuitive phenomenon: generated videos often exhibit higher local matching similarities than real videos, yet their matching probabilities are more diffuse and their bidirectional correspondence is less consistent. These differences persist even at comparable matching similarities, suggesting that the structure of visual correspondence provides forensic evidence beyond matching strength alone.
			Motivated by this insight, we propose Visual Token Cycle (VTC), a lightweight framework that models bidirectional probabilistic correspondence between learnable visual tokens. Rather than reducing correspondence to matching similarity, VTC jointly characterizes four complementary aspects: bidirectional consistency through round-trip return, matching ambiguity through transport entropy, matching strength through match similarity, and relative spatial displacement through motion residual. These properties are aggregated across multiple temporal strides to capture correspondence dynamics at different temporal scales.
			We further introduce GenVideo-SN, a shot-consistent, native-frame-rate evaluation protocol that mitigates sampling-related shortcuts. Extensive experiments demonstrate that VTC achieves mean AUROCs of 94.46\%, 94.37\%, and 95.28\% on GenVideo-SN, AI-Artist, and degraded videos, respectively, outperforming the strongest competing methods by 4.93, 1.84, and 6.49 percentage points with only 1.007M parameters and 0.487 GFLOPs per video.
			The code and data are publicly available at \url{https://shangwei5.github.io/VTC-project-page/}.
		\end{abstract}
		}
	
	\maketitle
	
	\begin{figure*}[t]
		\centering
		\includegraphics[width=\textwidth]{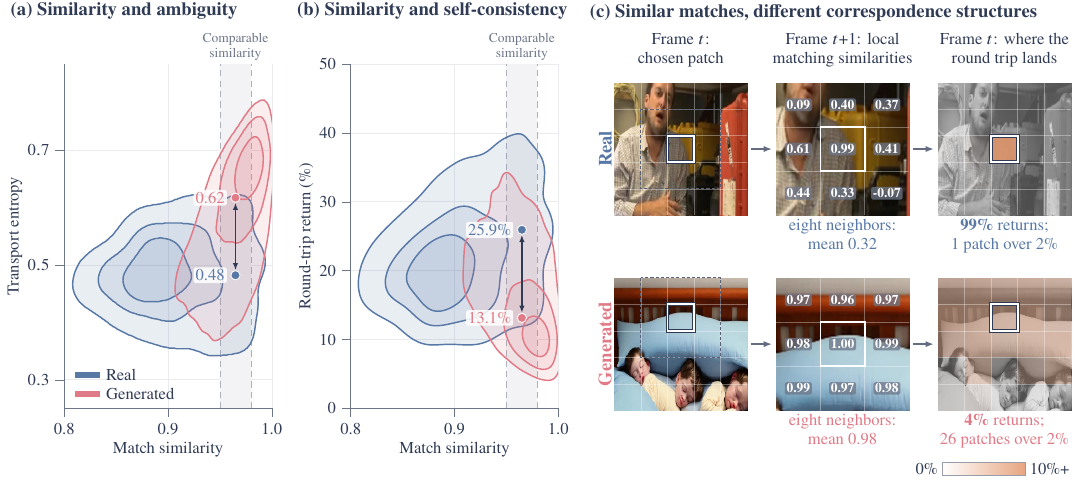}
		\caption{Motivation: strong visual matches can conceal ambiguous and weakly self-consistent correspondence.
			(a, b) Joint distributions of match similarity with transport entropy (a) and round-trip return (b) on GenVideo-SN. Each video is represented by the mean of each property over tokens, frame pairs, and temporal strides. Class densities are estimated separately and normalized to one, with contours enclosing the 30\%, 60\%, and 90\% of videos with the highest density. Within the gray band (0.95--0.98), real videos are paired with their nearest generated counterparts by similarity without replacement (median 0.966 for both groups). The dots at the band center indicate group medians of entropy or return.
			(c) Real (top) and generated (bottom) frame pairs where every patch finds its best match at the same spatial position. \textbf{Left:} A selected patch in frame $t$ (white box) and its eight neighbors. \textbf{Middle:} Matching similarities in the corresponding neighborhood of frame $t{+}1$. \textbf{Right:} Round-trip probability distribution over frame $t$. Despite comparable best-match similarities, the generated example exhibits greater matching ambiguity and lower round-trip return.}
		\label{fig:motivation}
	\end{figure*}
	
	\IEEEraisesectionheading{\section{Introduction}}
	
	\IEEEPARstart{T}{he} rapid advancement of video generation models has enabled the synthesis of increasingly realistic scenes, diverse motions, and complex dynamic interactions from textual or visual prompts. Alongside these advances, the potential misuse of AI-generated videos raises growing concerns about the authenticity and credibility of digital media. As generation quality improves, spatial forensic evidence becomes increasingly subtle, while the diversity of video generators and degradations introduced during video distribution further complicate reliable detection. Unlike static images, videos encode rich temporal relationships that describe how visual content persists and evolves across frames, offering opportunities for forensic analysis.
	
	Existing approaches to distinguishing real videos from AI-generated (fake) videos can be broadly categorized into image-based and video-based methods. Image-based methods primarily exploit spatial generation artifacts through local statistics, frequency analysis, and forgery-aware feature learning~\cite{npr,vib,aide,mlep}. Video-based methods further exploit temporal information by learning spatiotemporal forgery representations~\cite{tall,demamba}, analyzing the temporal evolution of visual features~\cite{restrav,d3,stall}, or characterizing local temporal dynamics~\cite{split,mtor,tsdnet}. Despite their promising performance, these methods primarily characterize how visual features change or how similar they remain across frames. However, matching similarity provides only a partial description of temporal relationships: a strong visual match may represent either a distinctive counterpart or one of many similarly plausible candidates. This motivates us to revisit temporal modeling from the perspective of visual correspondence: beyond how similar visual content appears across frames, what forensic evidence can be revealed by examining how it corresponds?
	
	\textbf{Observation: Strong visual matches can conceal ambiguous and weakly self-consistent correspondence.}
	Intuitively, imperfections in video generation might be expected to weaken visual matches across frames. However, consistent with the temporal over-regularity reported in recent studies~\cite{mtor}, generated videos often exhibit higher local matching similarities than real videos. More importantly, we find that such strong matches can coexist with unreliable correspondence. 
	As shown in Fig.~\ref{fig:motivation}(a) and (b), generated videos tend to exhibit higher match similarity, higher transport entropy, and lower round-trip return, indicating greater matching ambiguity and weaker bidirectional consistency. These differences persist even at comparable matching strengths. When real and generated videos are paired to obtain closely matched similarity distributions, their median transport entropies are 0.48 and 0.62, while their median round-trip returns are 25.9\% and 13.1\%. This trend also holds for frozen ImageNet-pretrained features without authenticity supervision (Appendix~D).
	
	To understand this phenomenon, we examine the local matching structures in Fig.~\ref{fig:motivation}(c). In both examples, the selected token finds a nearly identical match in the next frame, with similarities of 0.99 and 1.00, respectively. The critical difference lies in the distinguishability of the best match from competing candidates. In the real video, neighboring candidates exhibit an average matching similarity of only 0.32, compared with 0.98 in the generated video. Consequently, matching probability is concentrated on a distinctive counterpart in the former but distributed among multiple similar candidates in the latter. Such ambiguity can reduce the probability of recovering the original token through bidirectional matching, with round-trip returns of 99\% and 4\%, respectively. Notably, every token in both examples finds its best match at the same spatial location in the next frame. Neither the strength nor the displacement of the best matches adequately characterizes this difference in correspondence structure.
	
	These findings suggest that forensic evidence lies not only in how strongly visual content matches across frames, but also in how distinctly and consistently it can be matched. Motivated by this insight, we propose Visual Token Cycle (\vtc), a lightweight framework for correspondence-based temporal modeling in AI-generated video detection. \vtc{} represents each frame as a spatial grid of learnable visual tokens and establishes bidirectional probabilistic correspondence across frames. By preserving the distribution over competing candidates, \vtc{} jointly characterizes matching strength, ambiguity, and bidirectional consistency through match similarity, transport entropy, and round-trip return, respectively. To complement these matching responses with spatial information, we introduce motion residual, which measures local displacement relative to the overall displacement of visual tokens, reducing the influence of common motion. Aggregating these four complementary properties across multiple temporal strides captures correspondence characteristics at different temporal scales, yielding a compact 60-dimensional representation. Rather than enforcing consistent correspondence, \vtc{} learns its discriminative characteristics through end-to-end authenticity supervision, without explicit correspondence annotations or cycle-consistency constraints. Without relying on large pretrained encoders, optical flow estimation, or additional temporal networks, \vtc{} requires only 1.007M parameters and 0.487 GFLOPs per video.
	
	Reliable evaluation of temporal forensic evidence requires distinguishing generation-related characteristics from dataset biases, as differences in frame rate, duration, motion, resolution, compression, and perceptual quality can introduce unintended detection shortcuts~\cite{motionbias,qualityshortcut,jpegbias}. We find that the released GenVideo~\cite{demamba} test set contains real videos re-encoded at 3 FPS, whereas generated videos retain diverse native frame rates. Such asymmetric preprocessing can alter temporal relationships independently of video authenticity. To mitigate this sampling bias, we introduce GenVideo-SN, a shot-consistent, native-frame-rate evaluation protocol that restores the original real videos from MSR-VTT~\cite{msrvtt} and samples frames within individual shots after native-frame-rate decoding. Extensive experiments demonstrate that \vtc{} achieves mean AUROCs of 94.46\%, 94.37\%, and 95.28\% on GenVideo-SN, AI-Artist~\cite{tsdnet}, and GenVideo-SN under nine degradation conditions, respectively, outperforming the strongest competing methods by 4.93, 1.84, and 6.49 percentage points. Further controlled evaluations demonstrate the robustness of \vtc{} against common detection shortcuts.
	
	Our contributions are summarized as follows:
	\begin{itemize}
		\item We reveal a counterintuitive phenomenon in AI-generated videos: strong local visual matches can conceal ambiguous and weakly self-consistent correspondence, identifying correspondence structure as forensic evidence beyond matching similarity.
		
		\item We propose \vtc{}, a lightweight framework that characterizes bidirectional probabilistic correspondence through four complementary properties: round-trip return, transport entropy, match similarity, and motion residual, jointly aggregated across multiple temporal strides.
		
		\item We introduce GenVideo-SN, a shot-consistent, native-frame-rate evaluation protocol that mitigates sampling-related shortcuts, and provide extensive evaluations demonstrating superior cross-generator generalization, degradation robustness, and computational efficiency.
	\end{itemize}

	\section{Related Work}
	
	\noindent\textbf{AI-Generated Image Detection.}
	Early approaches to AI-generated image detection exploit low-level generation traces, including co-occurrence statistics~\cite{nataraj}, CNN-generated artifacts~\cite{cnnspot}, and frequency-domain artifacts~\cite{frank}. Recent studies further investigate neighboring-pixel relations~\cite{npr}, multi-granularity local entropy~\cite{mlep}, and lossless-coding statistics~\cite{cozzolino}. Another line of research leverages pretrained representations or generative models through CLIP features~\cite{univfd}, diffusion reconstruction errors~\cite{dire}, and information bottlenecks~\cite{vib}. Complementary approaches integrate semantic representations with local spatial and frequency-domain artifacts~\cite{fatformer,aide}. When extended to video detection, these methods primarily exploit frame-level forensic evidence without explicitly modeling temporal relationships.
	
	\noindent\textbf{AI-Generated Video Detection.}
	Existing video detectors characterize temporal forensic evidence through diverse representations. TALL~\cite{tall} and DeMamba~\cite{demamba} model spatiotemporal inconsistencies using thumbnail layouts and Mamba-based architectures, respectively, while video recognition models such as XCLIP~\cite{xclip} can also be adapted for detection. AIGVDet~\cite{aigvdet} combines appearance and optical-flow features. Other approaches characterize temporal relationships in pretrained feature spaces through feature trajectories~\cite{restrav}, second-order statistics~\cite{d3}, spatial and temporal likelihoods~\cite{stall}, or patch-level temporal dynamics~\cite{split}. TSC-Net~\cite{tsdnet} instead exploits frequency-aware temporal slices for efficient detection. Temporal inconsistencies have also been investigated in face forgery detection~\cite{stil,ftcn}. Meanwhile, benchmarks such as GenVideo~\cite{demamba} and GenVidBench~\cite{genvidbench} facilitate cross-generator evaluation.
	
	Recent studies reveal that generated videos can exhibit unusually strong temporal similarities rather than pronounced inconsistencies. Brokman et al.~\cite{overcoherence} exploit temporal over-coherence in frame-level embeddings, while MTOR~\cite{mtor} characterizes temporal over-regularity, including bidirectional best-match similarities between visual tokens. Beyond matching strength, we investigate the underlying correspondence structure, revealing that strong visual matches in generated videos can coexist with greater matching ambiguity and weaker bidirectional consistency.
	
	\noindent\textbf{Correspondence and Cycle Consistency.}
	Visual correspondence has been extensively studied in visual tracking and representation learning. Forward--backward consistency is commonly used to assess matching reliability~\cite{fberror}, while TimeCycle~\cite{timecycle} and Temporal Cycle-Consistency Learning~\cite{tcc} exploit cycle constraints to learn temporally consistent representations. Contrastive Random Walks~\cite{crw} and Probabilistic Warp Consistency~\cite{pwarpc} further model correspondence through probabilistic transitions.
	
	Unlike these studies, which primarily seek to establish reliable correspondence, we investigate correspondence reliability itself as forensic evidence. Rather than enforcing correspondence consistency during learning, our framework jointly characterizes matching strength, ambiguity, bidirectional consistency, and relative spatial displacement to uncover discriminative correspondence patterns associated with video generation.
	
	\noindent\textbf{Shortcuts in Generated-Content Detection.}
	Previous studies have identified unintended detection shortcuts arising from image size and JPEG compression~\cite{jpegbias}, video sampling and motion~\cite{motionbias}, and perceptual quality~\cite{qualityshortcut}. Cakiroglu et al.~\cite{vidaudit} further demonstrate that codec and appearance cues can reveal the source collection of real videos. These findings highlight the importance of distinguishing generation-related forensic evidence from incidental dataset characteristics, motivating our shot-consistent, native-frame-rate evaluation protocol and controlled evaluations under potential dataset biases.
	
	\begin{figure*}[t]
		\centering
		\includegraphics[width=\textwidth]{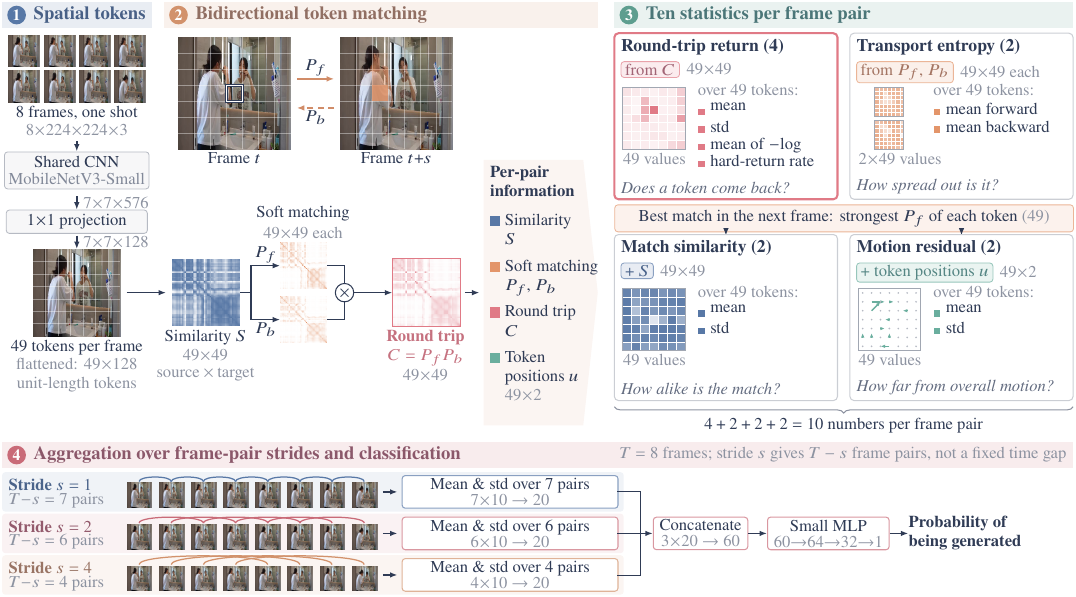}
		\caption{Overview of VTC. (1) Eight frames of one shot pass through a shared MobileNetV3-Small and a 1$\times$1 projection, giving 49 tokens of 128 dimensions per frame. (2) For a frame pair, the token similarity $S$ is turned into forward and backward soft matches $P_f$ and $P_b$ by a row-wise softmax in each direction; their product $C=P_fP_b$ is the round trip from each token back to its own frame. (3) Ten statistics summarize the pair: four from $C$ (round-trip return), two from $P_f$ and $P_b$ (transport entropy), and two each from the best forward match, read with $S$ (match similarity) or with the token positions (motion residual). (4) For strides 1, 2, and 4, the mean and standard deviation over frame pairs give 20 numbers per stride, and the concatenated 60 numbers feed a small MLP. Gray numbers are tensor shapes.}
		\label{fig:method}
	\end{figure*}
	\section{Visual Token Cycle}
	\label{sec:method}
	
	\vtc{} models temporal relationships through the correspondence of local visual content across frames. As illustrated in Fig.~\ref{fig:method}, we establish bidirectional probabilistic correspondence between spatial visual tokens, characterize it through four complementary properties, and aggregate these properties across multiple temporal strides for video detection.
	
	\subsection{Spatial Visual Tokens}
	Given $T$ frames $\{I_t\}_{t=1}^{T}$ sampled from a single shot, we employ a shared MobileNetV3-Small backbone $f_\theta$~\cite{mobilenet} to extract spatial features independently from each frame. A projector $g_\psi$, consisting of a $1\times1$ convolution followed by batch normalization, projects the features into a compact embedding space. The resulting features are spatially flattened and normalized to obtain visual tokens:
	\begin{equation}
		Z_t = \operatorname{Norm}(g_\psi(f_\theta(I_t)))
		\in \R^{N\times D},
		\label{eq:tokens}
	\end{equation}
	where $\operatorname{Norm}$ denotes token-wise $\ell_2$ normalization after spatial flattening, $N$ is the number of spatial tokens, and $D$ is the embedding dimension. In our implementation, $T=8$, $N=49$, and $D=128$. The extracted tokens are shared across all subsequent frame-pair correspondence computations.
	
	\subsection{Bidirectional Token Correspondence}
	Given a temporal stride $s\in\mathcal{S}=\{1,2,4\}$ and a frame pair $(I_t,I_{t+s})$, where $1\leq t\leq T-s$, we compute the pairwise cosine similarities between their visual tokens:
	\begin{equation}
		S^{(t,s)}=Z_tZ_{t+s}^{\mathsf T}\in\R^{N\times N}.
		\label{eq:affinity}
	\end{equation}
	For simplicity, we omit the superscript $(t,s)$ in the following formulation. The forward and backward matching probabilities are obtained by independently applying row-wise softmax:
	\begin{equation}
		P_f=\operatorname{softmax}_{\mathrm{row}}(S/\tau),\quad
		P_b=\operatorname{softmax}_{\mathrm{row}}(S^{\mathsf T}/\tau),
		\label{eq:transitions}
	\end{equation}
	where $\tau=0.07$ is the temperature. Specifically, $P_f(i,j)$ denotes the matching probability from source token $i$ to target token $j$, while $P_b(j,i)$ denotes the probability in the reverse direction. Unlike hard matching that retains only the most similar token, probabilistic correspondence preserves the distribution over all candidate matches, allowing us to characterize matching ambiguity and bidirectional consistency beyond matching similarity.
	
	\begin{figure*}[t]
		\centering
		\includegraphics[width=\textwidth]{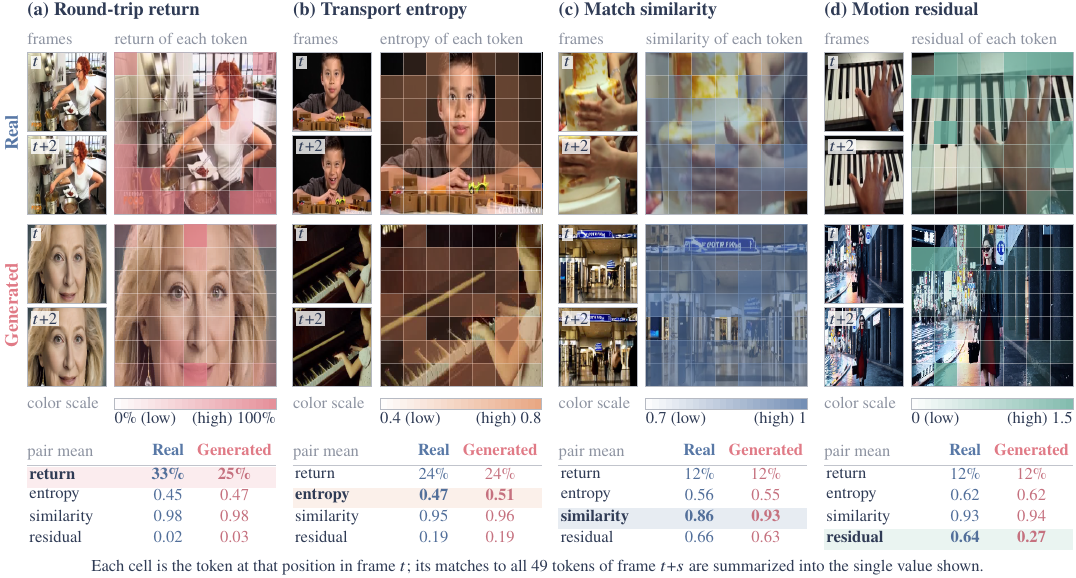}
		\caption{Real and generated frame pairs of GenVideo-SN that differ in one correspondence property while the other three remain comparable. Small images are frames $t$ and $t+s$. In the large image, each cell shows the value of the column's property for the token at that position in frame $t$, on the color scale below; the tables give the means of the four properties over the 49 tokens. (a) Real tokens exhibit higher return probabilities. (b) The generated matches are more spread out. (c) The generated best matches are more similar. (d) Real tokens exhibit larger motion residuals.}
		\label{fig:descriptorviews}
	\end{figure*}
	\subsection{Correspondence Properties}
	\vtc{} characterizes four complementary properties from the same visual correspondence, each answering a different question: \emph{Does it return? How ambiguous is it? How strong is the match? How does its motion differ from the overall motion?} These properties need not vary together: a strong match can be ambiguous or fail to return, while a consistent match can exhibit substantial motion residual. Fig.~\ref{fig:descriptorviews} illustrates real and generated frame pairs that differ in one correspondence property while the other three remain comparable.
	
	For a set of values $x=\{x_i\}_{i=1}^{n}$, we define its mean and standard deviation as
	\begin{equation}
		\mu(x)=\frac{1}{n}\sum_i x_i,\quad
		\sigma(x)=\sqrt{\frac{1}{n}\sum_i(x_i-\mu(x))^2+\eps},
		\label{eq:stats}
	\end{equation}
	where $\eps=10^{-8}$.
	
	\subsubsection{Round-Trip Return}
	To characterize bidirectional matching consistency, we compose the forward and backward matching probabilities:
	\begin{equation}
		C=P_fP_b\in\R^{N\times N}.
		\label{eq:cycle}
	\end{equation}
	The probability of returning to the original token $i$ is given by
	\begin{equation}
		q_i=C_{ii}=\sum_{j=1}^{N}P_f(i,j)P_b(j,i).
		\label{eq:return}
	\end{equation}
	A high return probability indicates that the forward and backward matches are mutually consistent. We use $\mu(q)$ and $\sigma(q)$ to characterize the overall return probability and its spatial variation, together with the mean negative-log return and hard return rate:
	\begin{equation}
		\ell_q=-\frac{1}{N}\sum_i\log\max(q_i,\eps),
	\end{equation}
	\begin{equation}
		h_q=\frac{1}{N}\sum_i\mathbf{1}\{\arg\max_k C_{ik}=i\}.
	\end{equation}
	The former emphasizes tokens with low return probabilities, while the latter measures the fraction of tokens whose most probable return is their original position.

	\subsubsection{Transport Entropy}
	
	While round-trip return measures bidirectional consistency, transport entropy characterizes the ambiguity of matching in each direction. Given a matching probability matrix $P$, the normalized entropy of its $i$-th row is
	\begin{equation}
		H(P,i)=-\frac{1}{\log N}\sum_j P_{ij}\log\max(P_{ij},\eps).
	\end{equation}
	A higher entropy indicates that matching probabilities are distributed more evenly among candidate tokens, making the correspondence more ambiguous. We compute the mean entropy in both directions as $e_f=\mu(H_f)$ and $e_b=\mu(H_b)$, where $H_f$ and $H_b$ contain the row entropies of $P_f$ and $P_b$, respectively.
	
	\subsubsection{Match Similarity}
	
	To retain the matching strength alongside its ambiguity and consistency, we measure the cosine similarity of each source token to its best forward match:
	\begin{equation}
		j_i=\arg\max_j P_f(i,j),\quad a_i=S_{i,j_i}.
	\end{equation}
	Unlike matching probabilities, which depend on competing candidates and the temperature, $a_i$ directly measures the feature similarity between two matched tokens. We use $\mu(a)$ and $\sigma(a)$ to characterize the strength and spatial variation of these matches.
	
	\subsubsection{Motion Residual}
	
	The preceding properties characterize matching responses without explicitly describing the spatial displacement of matched tokens. Let $u_i\in[-1,1]^2$ denote the spatial coordinates of token $i$. We compute the displacement $d_i=u_{j_i}-u_i$ of its best forward match and remove the common displacement across tokens:
	\begin{equation}
		m=\operatorname{median}_i(d_i),\quad \rho_i=\|d_i-m\|_2,
		\label{eq:residual}
	\end{equation}
	where the median is computed component-wise. The resulting motion residual describes local displacement relative to the overall displacement of the token grid, reducing the influence of common motion such as camera translation. We summarize this property using $\mu(\rho)$ and $\sigma(\rho)$.
	
	Finally, we concatenate the ten statistics derived from the four correspondence properties into a frame-pair representation $\varphi(t,s)$:
	\begin{equation}
		\begin{split}
			\varphi(t,s)=[&\mu(q),\sigma(q),\ell_q,h_q,e_f,e_b,\\
			&\mu(a),\sigma(a),\mu(\rho),\sigma(\rho)]\in\R^{10}.
		\end{split}
		\label{eq:pairdescriptor}
	\end{equation}
	The representation is differentiable with respect to the visual tokens except for the hard return rate and motion residual, which involve discrete matching decisions.

	\subsection{Temporal-Stride Aggregation and Classification}
	To capture correspondence variations at different temporal scales, we aggregate the frame-pair representations over multiple temporal strides. For each stride $s\in\mathcal{S}$, we compute the element-wise mean and standard deviation over all $T-s$ frame pairs:
	\begin{equation}
		v_s=[\mu_t(\varphi(t,s)),\sigma_t(\varphi(t,s))]\in\R^{20}.
		\label{eq:aggregation}
	\end{equation}
	The mean summarizes the overall correspondence properties, while the standard deviation captures their temporal variations. The representations from strides $\{1,2,4\}$ are concatenated into a video-level representation $v=[v_1,v_2,v_4]\in\R^{60}$.
	
	The resulting representation is fed into a lightweight MLP with batch normalization, ReLU activations, and layer widths of $60\rightarrow64\rightarrow32\rightarrow1$ to predict the authenticity of the input video. The framework is trained end-to-end using binary cross-entropy loss, without imposing explicit cycle-consistency constraints. This allows the detector to learn discriminative correspondence patterns rather than enforce consistent correspondence.

	\section{Experimental Setup}
	\label{sec:setup}
	\subsection{Datasets}
	\label{sec:data}
	\textbf{Training data.} 
	Following GenVideo~\cite{demamba}, we use 99,999 real videos from Youku-mPLUG~\cite{youku} and 98,359 generated videos from ten generators: ZeroScope~\cite{zeroscope2024}, I2VGen-XL~\cite{wang2023i2vgenxl}, SVD~\cite{blattmann2023stable}, VideoCrafter~\cite{chen2024videocrafter2}, Pika~\cite{pika2022}, DynamiCrafter~\cite{xing2024dynamicrafter}, SD~\cite{zhang2024pia}, SEINE~\cite{chen2023seine}, Latte~\cite{ma2025latte}, and OpenSora~\cite{opensora2024}.

	\textbf{GenVideo-SN.} 
	As discussed in the Introduction, the released GenVideo test set contains real videos re-encoded at 3 FPS, whereas generated videos retain diverse native frame rates. To mitigate this sampling bias, we restore the original real videos from MSR-VTT~\cite{msrvtt} and adopt shot-consistent sampling after native-frame-rate decoding, as summarized in Table~\ref{tab:gvsn}. The training videos and generated test videos remain unchanged. The original test video pool comprises $10{,}000$ real and $8{,}584$ generated videos from ten unseen generator collections: Sora~\cite{Brooks2024sora}, MorphStudio~\cite{morphstudio2023}, Gen2~\cite{esser2023structure}, HotShot~\cite{hotshot2023}, Lavie~\cite{wang2025lavie}, Show\_1~\cite{zhang2025show}, MoonValley~\cite{moonvalley2022}, Crafter~\cite{chen2023videocrafter1}, ModelScope~\cite{wang2023modelscope}, and WildScrape. 
	We construct GenVideo-SN by retaining videos that satisfy our shot-level sampling criteria and pairing each generated video collection with an equal number of real videos from a shared real-video pool.
	
	\begin{table}[t]
		\caption{The released GenVideo test set and GenVideo-SN.}
		\label{tab:gvsn}
		\centering\small
		\setlength{\tabcolsep}{3pt}
		\begin{tabular}{>{\raggedright\arraybackslash}p{0.21\columnwidth}>{\raggedright\arraybackslash}p{0.33\columnwidth}>{\raggedright\arraybackslash}p{0.36\columnwidth}}
			\toprule
			& GenVideo release & GenVideo-SN\\
			\midrule
			\textbf{Training videos} & Youku-mPLUG real and ten generators & unchanged\\
			\addlinespace[3pt]
			\textbf{Generated test videos} & ten generators & unchanged\\
			\addlinespace[3pt]
			\textbf{Real test videos} & MSR-VTT at 3 FPS, 24 frames each & original MSR-VTT, native 6--30 FPS\\
			\addlinespace[3pt]
			\textbf{Decoded frames} & not provided & all native frames with timestamps\\
			\addlinespace[3pt]
			\textbf{Shot boundaries} & not provided & FFmpeg scene detection, threshold 0.35\\
			\bottomrule
		\end{tabular}
	\end{table}
	
	\textbf{AI-Artist.} 
	To further evaluate generalization to recent video generators, we adopt AI-Artist~\cite{tsdnet}, which contains 380 generated videos from eight collections: Seedance (Film), Seedance 2.0~\cite{seedance2026seedance}, Kling 3.0~\cite{kling2026}, Runway Gen-4.5~\cite{Runway2025}, PixVerse V5.6~\cite{PixVerse2026}, Hailuo 2.3~\cite{Hailuo2025}, Luma Ray3.14~\cite{Luma2026}, and AI\_artists.
	For both test sets, each generated video collection is evaluated with an equal number of real videos sampled from GenVideo-SN, using the same test splits for all detectors. We exclude one video that does not satisfy our shot-level sampling criteria, resulting in 379 generated videos for evaluation.
	
	\subsection{Frame Sampling and Preprocessing}
	\label{sec:sampling}
	To avoid temporal discontinuities caused by scene cuts, we sample frames within individual shots. Shot boundaries are detected using the FFmpeg scene filter with a threshold of 0.35 and an analysis width of 160 pixels. Valid shots contain at least eight frames and span at least $7/24$ seconds. During training, a valid shot is randomly selected with probability proportional to its duration, while a fixed shot is used for each video during testing. For \vtc{}, eight distinct frames are uniformly sampled in time across the selected shot without interpolation or padding. After black border removal, the sampled frames are resized to $224\times224$ and normalized using ImageNet statistics.

	\subsection{Implementation Details}
	\vtc{} is implemented in PyTorch and trained on an NVIDIA RTX PRO 6000 GPU using Adam with a batch size of 32, no weight decay, and gradient clipping at 1. The MobileNetV3-Small backbone is initialized with ImageNet-1K weights. During the first 5K iterations, the early backbone layers are frozen, and we train the last backbone stage, projector, and classifier with learning rates of $10^{-4}$, $10^{-3}$, and $10^{-3}$, respectively. We then fine-tune the entire network for 50K iterations with learning rates of $10^{-4}$ for the early backbone layers and $3\times10^{-4}$ for the remaining parameters. Cosine learning rate schedules are adopted with a minimum learning rate of $10^{-5}$.
	Each training epoch contains all generated videos and an equal number of randomly sampled real videos. Data augmentation includes random horizontal and vertical flips, as well as JPEG compression (quality 50--95), Gaussian blur ($\sigma=0.1$--$3.0$), and Gaussian noise ($\sigma=5$--$50$) applied with a probability of 0.5. The same degradation type and strength are applied to all frames within a clip to preserve temporal consistency.
	
	\begin{table*}[t]
		\caption{Comparison with state-of-the-art detectors on GenVideo-SN in terms of ACC, AP, and AUROC (\%). (I) and (V) denote image- and video-based detectors. ACC is the balanced accuracy at a threshold of 0.5 and is not reported for D3 and STALL, whose scores are not probabilities. Mean is the average over the ten generators. The best result in each column is in bold.}
		\label{tab:main}
		\centering
		\begin{tabular}{ll*{10}{c}c}
			\toprule
			Method & Metric & Sora & \makecell{Morph\\Studio} & Gen2 & HotShot & Lavie & Show\_1 & \makecell{Moon\\Valley} & Crafter & \makecell{Model\\Scope} & \makecell{Wild\\Scrape} & Mean\\
			\midrule
			\multirow{3}{*}{MLEP (I)} & ACC & 50.00 & 50.29 & 54.80 & 58.15 & 46.10 & 48.93 & 44.81 & 50.30 & 57.50 & 52.23 & 51.31\\
			& AP & 51.01 & 59.42 & 65.94 & 61.55 & 49.06 & 57.57 & 53.75 & 57.73 & 66.09 & 59.78 & 58.19\\
			& AUROC & 52.30 & 67.20 & 76.93 & 59.74 & 54.77 & 67.84 & 65.78 & 66.28 & 73.15 & 66.56 & 65.05\\
			\midrule
			\multirow{3}{*}{NPR (I)} & ACC & 56.25 & 83.21 & 83.14 & 73.50 & \textbf{80.54} & 82.57 & 83.15 & 83.39 & 73.64 & 68.54 & 76.79\\
			& AP & 58.58 & 99.60 & 97.46 & 87.52 & \textbf{93.79} & \textbf{96.88} & 98.26 & \textbf{99.64} & 86.72 & 82.18 & 90.06\\
			& AUROC & 52.87 & 99.53 & 97.90 & 83.96 & \textbf{93.06} & \textbf{97.33} & 98.93 & \textbf{99.55} & 81.77 & 71.25 & 87.61\\
			\midrule
			\multirow{3}{*}{VIBAIGCD (I)} & ACC & 56.25 & 67.57 & 68.42 & 64.93 & 62.72 & 64.43 & 67.02 & 67.12 & 66.50 & 62.35 & 64.73\\
			& AP & 51.93 & 81.17 & 85.74 & 75.57 & 73.37 & 74.44 & 84.30 & 83.93 & 76.40 & 74.56 & 76.14\\
			& AUROC & 54.62 & 80.95 & 85.54 & 75.51 & 72.39 & 74.13 & 82.62 & 82.11 & 76.89 & 72.26 & 75.70\\
			\midrule
			\multirow{3}{*}{AIDE (I)} & ACC & 65.18 & 78.00 & 77.30 & 76.07 & 56.90 & 76.86 & 77.88 & 77.30 & 72.57 & 70.98 & 72.90\\
			& AP & 72.94 & 97.88 & \textbf{99.18} & 89.06 & 58.27 & 89.37 & \textbf{99.78} & 98.82 & 75.21 & 87.79 & 86.83\\
			& AUROC & 72.13 & 98.08 & \textbf{99.25} & 89.64 & 59.13 & 90.82 & \textbf{99.78} & 98.88 & 80.03 & 84.78 & 87.25\\
			\midrule
			\multirow{3}{*}{TALL (V)} & ACC & 63.39 & 63.99 & 63.80 & 64.36 & 46.40 & 48.57 & 63.26 & 63.80 & 63.93 & 56.47 & 59.80\\
			& AP & 69.01 & 91.28 & 88.50 & 85.67 & 54.31 & 50.29 & 81.20 & 93.17 & 79.18 & 73.95 & 76.66\\
			& AUROC & 71.97 & 90.57 & 90.40 & 87.35 & 49.02 & 47.86 & 83.62 & 93.00 & 82.49 & 70.60 & 76.69\\
			\midrule
			\multirow{3}{*}{XCLIP (V)} & ACC & 33.93 & 75.04 & 74.95 & 57.22 & 56.00 & 74.50 & 61.98 & 74.90 & 66.29 & 60.88 & 63.56\\
			& AP & 36.39 & 98.02 & 95.40 & 53.91 & 64.75 & 88.35 & 48.93 & 98.88 & 73.23 & 72.08 & 72.99\\
			& AUROC & 21.40 & 98.55 & 96.62 & 59.04 & 61.00 & 92.00 & 57.56 & 98.91 & 77.49 & 66.72 & 72.93\\
			\midrule
			\multirow{3}{*}{DeMamba (V)} & ACC & 12.50 & 59.83 & 59.85 & 54.91 & 58.25 & 59.72 & 46.81 & 60.05 & 58.36 & 50.07 & 52.03\\
			& AP & 34.44 & 96.74 & 87.85 & 62.26 & 77.88 & 85.92 & 40.35 & 95.25 & 79.21 & 69.57 & 72.95\\
			& AUROC & 10.30 & 97.16 & 89.22 & 62.17 & 79.15 & 89.13 & 37.03 & 95.77 & 81.13 & 62.20 & 70.33\\
			\midrule
			\multirow{3}{*}{D3 (V)} & ACC & \missing & \missing & \missing & \missing & \missing & \missing & \missing & \missing & \missing & \missing & \missing\\
			& AP & 69.10 & 80.68 & 83.05 & 84.51 & 79.02 & 80.31 & 84.03 & 88.53 & 69.13 & 74.02 & 79.24\\
			& AUROC & 75.80 & 83.35 & 86.92 & 88.04 & 82.00 & 85.57 & 88.32 & 89.93 & 73.91 & 78.50 & 83.23\\
			\midrule
			\multirow{3}{*}{ReStraV (V)} & ACC & 52.68 & 81.35 & 84.65 & \textbf{89.25} & 77.35 & \textbf{87.15} & 86.90 & 90.20 & 77.86 & 78.10 & 80.54\\
			& AP & 62.32 & 90.64 & 88.15 & 92.09 & 85.78 & 93.54 & 88.70 & 96.20 & 86.24 & 86.57 & 87.02\\
			& AUROC & 70.12 & 90.97 & 91.95 & 94.91 & 87.76 & 94.55 & 92.74 & 96.51 & 87.47 & 88.34 & 89.53\\
			\midrule
			\multirow{3}{*}{STALL (V)} & ACC & \missing & \missing & \missing & \missing & \missing & \missing & \missing & \missing & \missing & \missing & \missing\\
			& AP & 75.74 & 83.34 & 88.39 & 82.38 & 85.76 & 83.35 & 86.11 & 87.84 & 77.62 & 78.06 & 82.86\\
			& AUROC & 78.12 & 83.53 & 88.96 & 82.47 & 85.70 & 83.61 & 87.94 & 87.86 & 78.41 & 77.42 & 83.40\\
			\midrule
			\multirow{3}{*}{TSC-Net (V)} & ACC & 50.90 & \textbf{95.81} & 61.51 & 50.84 & 75.36 & 80.90 & \textbf{90.23} & \textbf{96.01} & \textbf{92.12} & \textbf{81.38} & 77.51\\
			& AP & 46.46 & 99.38 & 79.22 & 75.44 & 91.75 & 91.74 & 90.46 & 99.50 & 97.17 & \textbf{91.31} & 86.24\\
			& AUROC & 45.06 & 99.38 & 86.53 & 87.65 & 92.85 & 94.31 & 95.41 & 99.51 & 97.75 & \textbf{90.80} & 88.93\\
			\midrule
			\multirow{3}{*}{VTC (V)} & ACC & \textbf{83.93} & 88.95 & \textbf{89.09} & 88.38 & 72.97 & 83.43 & 87.06 & 89.19 & 88.29 & 79.01 & \textbf{85.03}\\
			& AP & \textbf{91.57} & \textbf{99.63} & 98.94 & \textbf{98.49} & 83.16 & 92.20 & 96.56 & 99.20 & \textbf{98.85} & 89.65 & \textbf{94.82}\\
			& AUROC & \textbf{92.22} & \textbf{99.65} & 98.99 & \textbf{98.49} & 81.01 & 92.52 & 96.56 & 99.19 & \textbf{98.84} & 87.12 & \textbf{94.46}\\
			\bottomrule
		\end{tabular}
	\end{table*}
	\subsection{Compared Methods}
	We compare \vtc{} with eleven representative detectors, including four image-based methods: MLEP~\cite{mlep}, NPR~\cite{npr}, VIBAIGCD~\cite{vib}, and AIDE~\cite{aide}, and seven video-based methods: TALL~\cite{tall}, XCLIP~\cite{xclip}, DeMamba~\cite{demamba}, D3~\cite{d3}, ReStraV~\cite{restrav}, STALL~\cite{stall}, and TSC-Net~\cite{tsdnet}. All trainable detectors are trained on the same GenVideo training set, retaining their respective preprocessing and training configurations unless otherwise specified. Video-based detectors sample frames within individual shots following Section~\ref{sec:sampling}. XCLIP is adapted for detection using its vision encoder with temporal mean pooling, while TSC-Net is retrained using the sampling and augmentation strategies of \vtc{}. D3 and STALL are training-free, with STALL using its released DINOv3 ViT-L/16 backbone and VATEX calibration statistics. All methods are evaluated on the same test splits.
	
	\begin{table*}[t]
		\caption{Comparison with state-of-the-art detectors on AI-Artist in terms of ACC, AP, and AUROC (\%). Notation follows Table~\ref{tab:main}.}
		\label{tab:extra}
		\centering
		\begin{tabular}{ll*{8}{c}c}
			\toprule
			Method & Metric & \makecell{Seedance\\(Film)} & \makecell{Seedance\\2.0} & \makecell{Kling\\3.0} & \makecell{Runway\\Gen-4.5} & \makecell{PixVerse\\V5.6} & \makecell{Hailuo\\2.3} & \makecell{Luma\\Ray3.14} & AI\_artists & Mean\\
			\midrule
			\multirow{3}{*}{MLEP (I)} & ACC & 45.46 & 44.12 & 45.65 & 71.25 & 69.23 & 47.15 & 75.00 & 50.00 & 55.98\\
			& AP & 47.40 & 56.47 & 47.08 & 80.75 & 76.41 & 55.17 & 82.34 & 49.35 & 61.87\\
			& AUROC & 45.79 & 67.56 & 47.64 & 80.87 & 80.21 & 64.82 & 88.00 & 45.15 & 65.00\\
			\midrule
			\multirow{3}{*}{NPR (I)} & ACC & 62.73 & 39.71 & 75.00 & 83.75 & 83.34 & 85.72 & 85.00 & 42.50 & 69.71\\
			& AP & 71.16 & 36.68 & 84.38 & 91.78 & 92.77 & 93.16 & 96.52 & 46.48 & 76.62\\
			& AUROC & 67.60 & 24.13 & 81.38 & 93.37 & 95.07 & 97.14 & 96.00 & 30.46 & 73.15\\
			\midrule
			\multirow{3}{*}{VIBAIGCD (I)} & ACC & 60.91 & 57.36 & 58.70 & 68.75 & 57.70 & 65.71 & 65.00 & 55.00 & 61.14\\
			& AP & 61.86 & 58.85 & 58.74 & 68.26 & 58.70 & 69.01 & 79.46 & 55.83 & 63.84\\
			& AUROC & 60.40 & 59.60 & 60.21 & 72.62 & 60.29 & 70.12 & 75.00 & 57.31 & 64.44\\
			\midrule
			\multirow{3}{*}{AIDE (I)} & ACC & 67.28 & 36.77 & 71.74 & 70.00 & 65.39 & 74.29 & 75.00 & 47.50 & 63.49\\
			& AP & 84.77 & 45.50 & 89.23 & 84.27 & 72.31 & 97.67 & 72.23 & 48.15 & 74.27\\
			& AUROC & 79.90 & 34.00 & 86.91 & 84.94 & 72.91 & 98.04 & 81.00 & 45.82 & 72.94\\
			\midrule
			\multirow{3}{*}{TALL (V)} & ACC & 61.82 & 63.24 & 64.13 & 62.50 & 65.39 & 65.72 & 70.00 & 50.00 & 62.85\\
			& AP & 75.49 & 62.85 & 78.68 & 81.10 & 83.31 & 84.08 & 76.41 & 47.58 & 73.69\\
			& AUROC & 76.00 & 71.45 & 79.66 & 82.25 & 83.83 & 87.06 & 76.00 & 50.13 & 75.80\\
			\midrule
			\multirow{3}{*}{XCLIP (V)} & ACC & 59.09 & 42.65 & 57.61 & 38.75 & 39.75 & 75.72 & 40.00 & 25.00 & 47.32\\
			& AP & 55.37 & 42.86 & 61.83 & 42.28 & 40.01 & 88.31 & 41.64 & 32.80 & 50.64\\
			& AUROC & 55.44 & 40.92 & 62.19 & 39.62 & 33.93 & 90.53 & 28.00 & 12.26 & 45.36\\
			\midrule
			\multirow{3}{*}{DeMamba (V)} & ACC & 32.73 & 16.18 & 29.35 & 31.25 & 24.36 & 51.43 & 10.00 & 7.92 & 25.40\\
			& AP & 42.79 & 32.36 & 43.35 & 36.43 & 34.92 & 68.52 & 33.37 & 31.07 & 40.35\\
			& AUROC & 32.23 & 7.09 & 27.98 & 23.31 & 17.88 & 67.43 & 2.00 & 2.33 & 22.53\\
			\midrule
			\multirow{3}{*}{D3 (V)} & ACC & \missing & \missing & \missing & \missing & \missing & \missing & \missing & \missing & \missing\\
			& AP & 71.17 & 89.43 & 74.86 & 75.09 & 79.05 & 83.46 & 79.94 & 71.32 & 78.04\\
			& AUROC & 78.98 & 88.67 & 80.15 & 80.62 & 83.69 & 88.41 & 81.00 & 78.28 & 82.48\\
			\midrule
			\multirow{3}{*}{ReStraV (V)} & ACC & 65.45 & 75.00 & 67.39 & 63.75 & 74.36 & 70.00 & 75.00 & 66.25 & 69.65\\
			& AP & 79.42 & 89.04 & 80.73 & 75.91 & 81.43 & 85.56 & 94.88 & 73.31 & 82.54\\
			& AUROC & 85.26 & 91.52 & 86.25 & 83.06 & 88.17 & 88.73 & 92.00 & 79.56 & 86.82\\
			\midrule
			\multirow{3}{*}{STALL (V)} & ACC & \missing & \missing & \missing & \missing & \missing & \missing & \missing & \missing & \missing\\
			& AP & 67.47 & 63.49 & 66.63 & 85.63 & 86.33 & 86.13 & 90.25 & 66.57 & 76.56\\
			& AUROC & 68.60 & 63.24 & 62.00 & 88.19 & 84.42 & 83.92 & 86.00 & 71.45 & 75.98\\
			\midrule
			\multirow{3}{*}{TSC-Net (V)} & ACC & 70.00 & 73.53 & 65.22 & 53.75 & 67.95 & 50.00 & 55.00 & 64.17 & 62.45\\
			& AP & 94.18 & \textbf{98.07} & 83.68 & 88.48 & 98.26 & 80.71 & 95.73 & \textbf{85.55} & 90.58\\
			& AUROC & \textbf{94.18} & \textbf{98.36} & 80.62 & 91.63 & \textbf{98.49} & 90.04 & 96.00 & \textbf{90.95} & 92.53\\
			\midrule
			\multirow{3}{*}{VTC (V)} & ACC & \textbf{85.45} & \textbf{79.41} & \textbf{86.96} & \textbf{87.50} & \textbf{87.18} & \textbf{88.57} & \textbf{90.00} & \textbf{71.67} & \textbf{84.59}\\
			& AP & \textbf{94.49} & 88.26 & \textbf{97.70} & \textbf{99.33} & \textbf{98.46} & \textbf{99.13} & \textbf{100.00} & 81.77 & \textbf{94.89}\\
			& AUROC & 93.72 & 86.51 & \textbf{97.64} & \textbf{99.31} & \textbf{98.49} & \textbf{99.10} & \textbf{100.00} & 80.16 & \textbf{94.37}\\
			\bottomrule
		\end{tabular}
	\end{table*}
	\subsection{Evaluation Metrics}
	We report balanced accuracy (ACC), average precision (AP), and area under the receiver operating characteristic curve (AUROC), all expressed as percentages. ACC is computed using a decision threshold of 0.5 and is not reported for D3 and STALL, which output non-probabilistic scores. All metrics are computed for each generator collection and then averaged across collections.
	To evaluate robustness, we apply Gaussian blur ($\sigma=1,2,3$), JPEG compression (quality factors of 90, 70, and 50), and Gaussian noise ($\sigma=10,30,50$ in pixel intensity) to GenVideo-SN. We further evaluate computational efficiency in terms of parameter count, GFLOPs (counting multiply--accumulate operations following~\cite{tsdnet}), and processing time per video. All runtime measurements are conducted on the same GPU with a batch size of 1, reporting preprocessing and model inference times separately and excluding disk I/O, video decoding, and shot boundary detection.

	\section{Comparison with State-of-the-Arts}
	\label{sec:results}
	\subsection{Results on GenVideo-SN}
	As shown in Table~\ref{tab:main}, \vtc{} achieves the highest mean ACC, AP, and AUROC of 85.03\%, 94.82\%, and 94.46\%, respectively, outperforming the strongest competing method by 4.93 percentage points in mean AUROC. Although several competing methods achieve superior performance on individual generators, their detection performance varies considerably across generators. For example, Sora remains challenging for most detectors, whereas \vtc{} achieves an AUROC of 92.22\%, exceeding the second-best result by 14.10 percentage points. Moreover, \vtc{} is the only detector that maintains an AUROC above 80\% across all ten generator collections. These results demonstrate that correspondence-based temporal modeling provides effective forensic evidence across diverse video generators.
	
	\begin{figure*}[t]
		\centering
		\includegraphics[width=\textwidth]{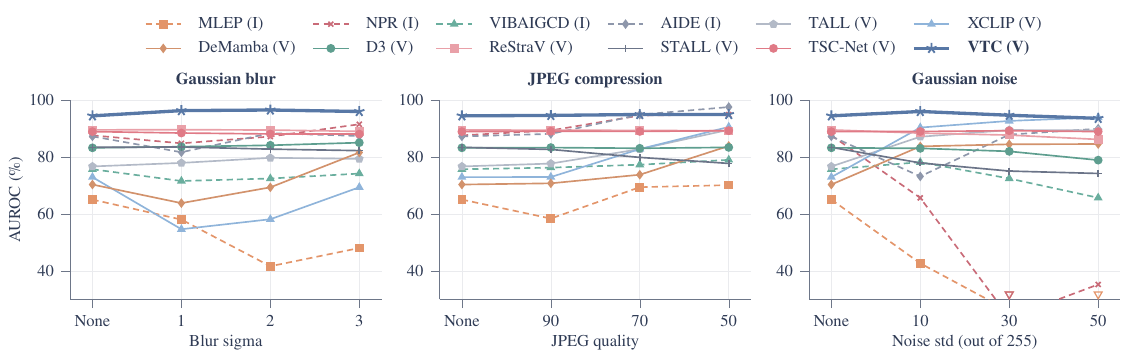}
		\caption{AUROC on GenVideo-SN under Gaussian blur, JPEG compression, and Gaussian noise of increasing strength; None is the undegraded test set. Dashed lines are image-based and solid lines video-based detectors. Open triangles at the lower edge mark values below 30\%.}
		\label{fig:degradation}
	\end{figure*}
	
	\subsection{Results on AI-Artist}
	Table~\ref{tab:extra} presents the detection results on eight collections from recent video generators. \vtc{} achieves the highest mean ACC, AP, and AUROC of 84.59\%, 94.89\%, and 94.37\%, respectively, surpassing the strongest competing method by 1.84 percentage points in mean AUROC. In particular, \vtc{} achieves an AUROC above 97\% on five collections, demonstrating its effectiveness in detecting videos produced by recent high-fidelity generators. Beyond threshold-independent metrics, \vtc{} achieves the highest ACC across all eight collections without adjusting the decision threshold for individual generators. This indicates that its discriminative capability translates into effective classification under a fixed decision threshold. 
	Further analysis of threshold-dependent metrics, including true positive and false positive rates, is provided in Appendix~B.

	\subsection{Robustness to Degradations}
	Fig.~\ref{fig:degradation} compares the robustness of different detectors under Gaussian blur, JPEG compression, and Gaussian noise. Across the nine degradation conditions, \vtc{} achieves the highest mean AUROC of 95.28\%, outperforming the second-best method by 6.49 percentage points. In particular, \vtc{} achieves mean AUROCs of 96.27\%, 94.83\%, and 94.75\% under blur, compression, and noise, respectively, demonstrating consistently strong performance across different degradation types. 
	It ranks first under seven of the nine conditions and maintains an AUROC of 93.58\% even under the strongest Gaussian noise. These results suggest that correspondence-based temporal modeling provides discriminative forensic cues that remain effective even when the spatial appearance of individual frames is substantially degraded.

	\begin{figure*}[t]
		\centering
		\includegraphics[width=\textwidth]{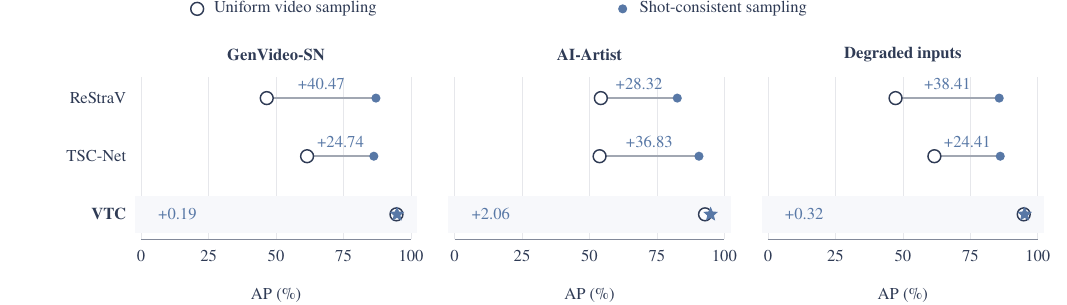}
		\caption{AP of ReStraV, TSC-Net, and VTC trained with uniform frame sampling across the entire video (open circles) or within individual shots (filled markers) and evaluated on identical test inputs. The third panel averages nine degradation conditions on GenVideo-SN. Numbers indicate AP gains in percentage points.}
		\label{fig:trainingap}
	\end{figure*}
	
	\subsection{Effect of Shot-Consistent Training}
	To investigate the effect of shot-consistent sampling during training, we compare ReStraV, TSC-Net, and \vtc{} trained with eight frames uniformly sampled either across the entire video or within individual shots, while keeping the test inputs unchanged.
	As shown in Fig.~\ref{fig:trainingap}, shot-consistent training substantially improves the detection performance of ReStraV and TSC-Net, with AP gains ranging from 24.41 to 40.47 percentage points across the three evaluation settings. In contrast, the AP of \vtc{} varies by at most 2.06 percentage points. One possible explanation is that shot transitions introduce abrupt temporal changes unrelated to generation artifacts, which can interfere with trajectory- and slice-based temporal modeling. By jointly characterizing multiple correspondence properties and aggregating them across frame pairs and temporal strides, \vtc{} may reduce the influence of such abrupt changes on the video-level representation. The relatively stable performance of \vtc{} across training protocols further demonstrates its robustness to variations in training inputs.

	\subsection{Efficiency}
	Table~\ref{tab:efficiency} compares the model size, computational cost, and processing time of different detectors. With only 1.007M parameters and 0.487 GFLOPs per video, \vtc{} has the smallest model size and requires substantially less computation than most competing detectors. This efficiency benefits from directly modeling correspondence between compact visual tokens rather than relying on large pretrained encoders or additional temporal networks. Although TSC-Net has a lower computational cost in the model forward pass, its frequency-aware slice construction introduces additional preprocessing overhead. In contrast, the simple preprocessing of \vtc{} contributes to the shortest total processing time of 4.118 ms per video. As shown in Fig.~\ref{fig:efficiency}, \vtc{} simultaneously achieves the highest mean AUROC and the lowest measured processing time on both benchmarks, demonstrating a favorable trade-off between detection performance and computational efficiency.
	
	\begin{table*}[t]
		\begin{minipage}[c]{0.66\textwidth}
			\caption{Model size, computation, and time per video at batch size 1. Prep.\ is the non-learnable preprocessing and Model the forward pass; the total time of VTC and STALL also includes host-to-device transfer. The lowest value in each column is in bold.}
			\label{tab:efficiency}
			\centering\small
			\setlength{\tabcolsep}{6pt}
			\begin{tabular}{lccccccc}
				\toprule
				& Params & \multicolumn{3}{c}{GFLOPs} & \multicolumn{3}{c}{Time (ms)}\\
				\cmidrule(lr){3-5}\cmidrule(lr){6-8}
				Method & (M) & Prep. & Model & Total & Prep. & Model & Total\\
				\midrule
				MLEP (I) & 1.441 & \textbf{0.012} & 14.350 & 14.362 & 7.975 & 5.998 & 13.973\\
				NPR (I) & 1.438 & \textbf{0.012} & 14.010 & 14.022 & 5.495 & 2.185 & 7.680\\
				VIBAIGCD (I) & 430.000 & \textbf{0.012} & 415.200 & 415.212 & 8.322 & 30.500 & 38.822\\
				AIDE (I) & 897.800 & 1.131 & 225.700 & 226.831 & 68.972 & 20.580 & 89.552\\
				\midrule
				TALL (V) & 86.920 & \textbf{0.012} & 15.210 & 15.222 & 4.903 & 9.496 & 14.399\\
				XCLIP (V) & 121.300 & \textbf{0.012} & 135.400 & 135.412 & 4.736 & 10.780 & 15.516\\
				DeMamba (V) & 125.700 & \textbf{0.012} & 141.600 & 141.612 & 8.608 & 15.940 & 24.548\\
				D3 (V) & 121.300 & \textbf{0.012} & 135.400 & 135.412 & 5.872 & 10.950 & 16.822\\
				ReStraV (V) & 20.060 & \textbf{0.012} & 44.200 & 44.212 & 8.137 & 5.307 & 13.444\\
				STALL (V) & 303.200 & \textbf{0.012} & 487.028 & 487.040 & 18.176 & 37.948 & 56.282\\
				TSC-Net (V) & 1.731 & 0.078 & \textbf{0.109} & \textbf{0.187} & 3.198 & \textbf{1.478} & 4.676\\
				VTC (V) & \textbf{1.007} & \textbf{0.012} & 0.475 & 0.487 & \textbf{1.143} & 2.936 & \textbf{4.118}\\
				\bottomrule
			\end{tabular}
		\end{minipage}\hfill
		\begin{minipage}[c]{0.315\textwidth}
			\figurecaptype
			\centering
			\includegraphics{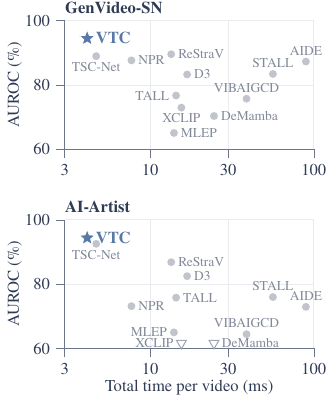}
			\caption{Mean AUROC against total time per video (Table~\ref{tab:efficiency}) for VTC (star) and the eleven compared detectors on GenVideo-SN and AI-Artist; triangles mark detectors below 60\%.}
			\label{fig:efficiency}
		\end{minipage}
	\end{table*}
	
	\subsection{Robustness to Detection Shortcuts}
	\label{sec:shortcuts}
	
	To examine whether the performance of \vtc{} relies on known detection shortcuts~\cite{motionbias,qualityshortcut,jpegbias}, we conduct controlled evaluations with respect to frame rate, duration, motion, perceptual quality, resolution, and JPEG encoding. Across these evaluations, \vtc{} consistently outperforms competing detectors, achieving AUROCs ranging from 90.16\% to 97.98\%. In particular, its AUROC remains at 90.16\% under duration matching and above 91\% under motion and perceptual quality matching. Moreover, \vtc{} maintains stable performance across different JPEG encoding orders, with AUROCs ranging from 97.78\% to 97.98\%. These results suggest that the detection advantage of \vtc{} is not merely attributable to these dataset biases. Detailed evaluation protocols, quantitative comparisons, and further analyses of individual detection shortcuts are provided in Appendix~A.
	
	\section{Analysis of Correspondence Evidence}
	\label{sec:mechanism}
	
	\begin{table}[t]
		\caption{AUROC (\%) of logistic-regression probes on frozen VTC representations with progressively added properties. Row 1 is a frame-level reference without token correspondence; row 5 uses the full representation, replacing the VTC MLP with the probe.}
		\label{tab:buildup}
		\centering\small
		\setlength{\tabcolsep}{2.2pt}
		\resizebox{\columnwidth}{!}{
			\begin{tabular}{ccccccc}
				\toprule
				Row & Return & Entropy & Similarity & \begin{tabular}[c]{@{}c@{}}Motion\\Residual\end{tabular} & GenVideo-SN & AI-Artist\\
				\midrule
				1 & & & & & 87.30 & 87.36\\
				2 & \checkmark & & & & 89.01 & 90.10\\
				3 & \checkmark & \checkmark & & & 91.52 & 91.68\\
				4 & \checkmark & \checkmark & \checkmark & & 94.13 & 94.32\\
				5 & \checkmark & \checkmark & \checkmark & \checkmark & \textbf{94.61} & \textbf{94.39}\\
				\bottomrule
			\end{tabular}
		}
	\end{table}
	
	\begin{figure}[t]
		\centering
		\includegraphics[width=\columnwidth]{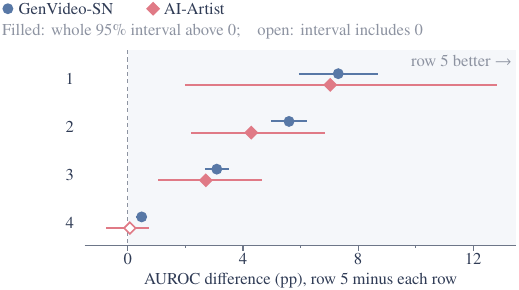}
		\caption{AUROC difference in percentage points (pp) between row 5 of Table~\ref{tab:buildup} and each of rows 1--4 on GenVideo-SN (circles) and AI-Artist (diamonds), with 95\% intervals from 5,000 paired bootstrap resamples of the test videos. Filled markers have intervals above zero.}
		\label{fig:buildupci}
	\end{figure}
	
	\subsection{Contribution of the Four Properties}
	\label{sec:cyclecontribution}
	To investigate the contribution of each correspondence property, we train logistic regression probes on the frozen visual token representations of \vtc{}, progressively incorporating the four properties. For comparison, we construct a frame-level representation using the cosine similarity between spatially averaged tokens, aggregated over the same temporal strides.
	
	\begin{table}[t]
		\caption{AUROC (\%) of VTC with different stride sets. Pairs is the number of frame pairs, Deg.\ the average over the nine degradation conditions, and Avg.\ the average of the three preceding columns.}
		\label{tab:strides}
		\centering\small
		\setlength{\tabcolsep}{5pt}
		\begin{tabular}{lccccc}
			\toprule
			Strides & Pairs & GenVideo-SN & AI-Artist & Deg. & Avg.\\
			\midrule
			$\{1\}$ & 7 & 94.32 & 93.28 & 95.03 & 94.21\\
			$\{1,2\}$ & 13 & \textbf{94.63} & 92.97 & 94.53 & 94.04\\
			\midrule
			$\{1,2,4\}$ & 17 & 94.46 & \textbf{94.37} & \textbf{95.28} & \textbf{94.70}\\
			\bottomrule
		\end{tabular}
	\end{table}
	
	As shown in Table~\ref{tab:buildup}, round-trip return alone outperforms the frame-level similarity representation on both benchmarks, demonstrating the discriminative value of local visual correspondence. Incorporating transport entropy further improves AUROC by 2.51 and 1.58 percentage points on GenVideo-SN and AI-Artist, respectively. Interestingly, adding match similarity yields further substantial improvements, indicating that matching strength remains informative when considered together with matching ambiguity and bidirectional consistency. This supports our observation in Fig.~\ref{fig:motivation} that these properties capture different aspects of visual correspondence.
	
	Motion residual provides complementary information about spatial displacement, further improving the performance on both benchmarks. The full representation achieves the highest AUROC of 94.61\% and 94.39\%, respectively. Furthermore, the paired bootstrap confidence intervals in Fig.~\ref{fig:buildupci} confirm the advantages of the full representation over the first three configurations on both benchmarks, as well as the contribution of motion residual on GenVideo-SN. These results demonstrate the effectiveness of jointly modeling multiple correspondence properties rather than relying on individual matching responses.

	\begin{table*}[!t]
		\caption{VTC on modified input frames. Repeated turns each of the eight frames into a static clip and averages the eight scores. Parentheses give the change from the normal input in percentage points.}
		\label{tab:counterfactual}
		\centering\small
		\setlength{\tabcolsep}{5pt}
		\begin{tabular}{lcccccc}
			\toprule
			& \multicolumn{3}{c}{GenVideo-SN} & \multicolumn{3}{c}{AI-Artist}\\
			\cmidrule(lr){2-4}\cmidrule(lr){5-7}
			Input & ACC & AP & AUROC & ACC & AP & AUROC\\
			\midrule
			Normal & 85.03 & 94.82 & 94.46 & 84.59 & 94.89 & 94.37\\
			Reversed & 83.11 ($-$1.92) & 92.84 ($-$1.98) & 92.81 ($-$1.65) & 84.80 (+0.21) & 94.12 ($-$0.77) & 93.50 ($-$0.87)\\
			Shuffled & 82.41 ($-$2.62) & 90.07 ($-$4.75) & 90.43 ($-$4.03) & 85.55 (+0.96) & 93.33 ($-$1.56) & 92.74 ($-$1.63)\\
			Repeated & 73.54 ($-$11.49) & 89.41 ($-$5.41) & 89.07 ($-$5.39) & 73.32 ($-$11.27) & 93.04 ($-$1.85) & 92.05 ($-$2.32)\\
			\bottomrule
		\end{tabular}
	\end{table*}
	
	\subsection{Temporal Strides}
	Table~\ref{tab:strides} compares the performance of \vtc{} with different temporal stride configurations. While a single stride already provides strong detection performance, combining strides $\{1,2,4\}$ achieves the highest average AUROC of 94.70\%. In particular, introducing stride 4 into the configuration of $\{1,2\}$ improves AUROC by 1.40 and 0.75 percentage points on AI-Artist and degraded videos, respectively, with a slight decrease of 0.17 percentage points on GenVideo-SN. 
	Short temporal strides capture subtle changes between nearby frames, whereas longer strides allow correspondence discrepancies to emerge over larger temporal gaps. Modeling these complementary temporal relationships reduces reliance on a single temporal scale and provides more effective forensic representations across different evaluation conditions.

	\begin{figure*}[t]
		\centering
		\includegraphics[width=\textwidth]{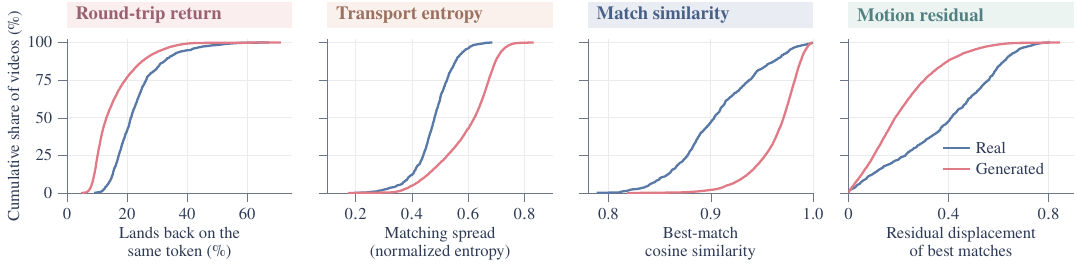}
		\caption{Cumulative distributions of the four correspondence properties over the GenVideo-SN test videos. Each video contributes the mean of a property over its tokens, frame pairs, and strides.}
		\label{fig:properties}
	\end{figure*}
	
	\subsection{Static and Reordered Inputs}
	To investigate the role of temporal correspondence in \vtc{}, we evaluate the trained model under three modified input settings: Repeated, Reversed, and Shuffled. For Repeated, each sampled frame is replicated to form a static clip, and the predictions of the eight static clips are averaged. Reversed and Shuffled reverse and randomly rearrange the original frame sequence, respectively.
	
	As shown in Table~\ref{tab:counterfactual}, \vtc{} retains considerable discriminative capability on static inputs, suggesting that local correspondence also captures spatial forensic cues, such as the distinctiveness of visual tokens within a frame. Nevertheless, replacing the original video with static clips reduces AUROC by 5.39 and 2.32 percentage points on GenVideo-SN and AI-Artist, respectively, demonstrating the additional forensic value of cross-frame correspondence. Moreover, shuffling the frame sequence leads to larger AUROC reductions (4.03 and 1.63 percentage points) than reversing it (1.65 and 0.87 percentage points). This suggests that \vtc{} is sensitive to the natural temporal organization of visual content rather than merely the direction of time. Together, these results demonstrate that correspondence-based modeling can exploit both spatial forensic evidence and temporal relationships, providing a richer representation for video detection.

	\begin{figure*}[!t]
		\centering
		\includegraphics[width=\textwidth]{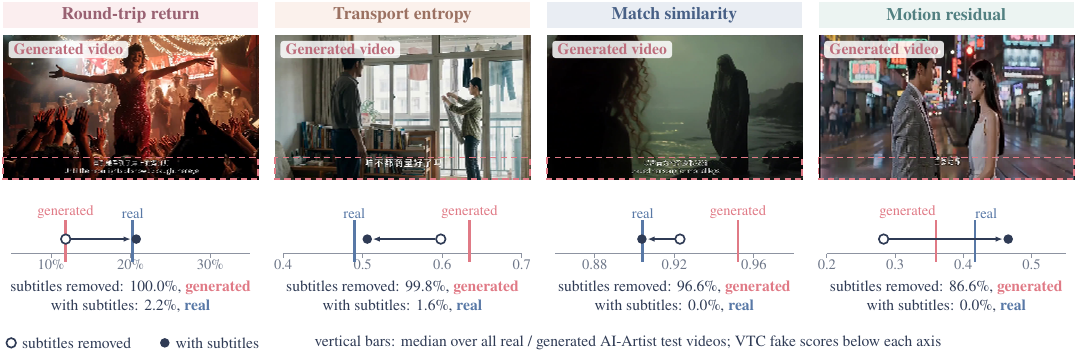}
		\caption{Burned-in subtitles move the correspondence properties of generated videos toward those of real videos. Each column shows one generated AI-Artist video and one property, with the subtitles (filled circle) and after the bottom 15\% of each frame, which holds the subtitles (dashed box), is removed (open circle). Vertical bars are the medians over all real and all generated AI-Artist test videos. The VTC scores of both versions are given below each axis.}
		\label{fig:subtitles}
	\end{figure*}
	
	\subsection{Correspondence Statistics of Real and Fake Videos}
	Fig.~\ref{fig:properties} compares the distributions of the four correspondence properties on GenVideo-SN, with further analysis on AI-Artist provided in Appendix~C.
	Compared with real videos, generated videos tend to have higher match similarity and transport entropy, but lower round-trip return and motion residual. Notably, even among tokens with best-match similarities of at least 0.95, 54\% of generated tokens have a round-trip return below 10\%, compared with only 10\% of real tokens. 
	This suggests that even strong visual matches in generated videos are less likely to remain consistent under bidirectional matching.

	We further examine frame pairs in which each token finds its best match at the same spatial location in the next frame, as in Fig.~\ref{fig:motivation}(c). Under this condition, real and generated frame pairs have almost identical median match similarities (0.994 and 0.995, respectively). However, their median round-trip returns differ considerably (36.5\% vs.\ 16.5\%), as do their median forward transport entropies (0.41 vs.\ 0.60). In other words, even when real and generated videos have similar matching strengths and no displacement of the best matches, they can still be distinguished by how their matching probabilities are distributed and how consistently the matches return. This further explains the advantage of jointly modeling these properties in \vtc{}.

	\subsection{Discussion and Limitations}
	\label{sec:discussion}
	Although \vtc{} achieves strong performance across different generators and evaluation conditions, overlaid content such as subtitles may interfere with correspondence modeling. Unlike the generated scene, subtitles often contain sharp and distinctive structures, which can alter the correspondence properties of the video. As illustrated in Fig.~\ref{fig:subtitles}, the presence of subtitles shifts the correspondence properties of generated videos toward those of real videos, causing incorrect predictions. After cropping the bottom 15\% of each frame containing the subtitles, \vtc{} correctly identifies all four examples as generated. These observations suggest that distinguishing generated content from subsequently added visual elements could further improve detection reliability.
	
	Another limitation is that the compact $7\times7$ token grid, while enabling efficient correspondence modeling, may overlook fine-grained local variations. Future work will explore content-aware correspondence modeling and finer spatial representations, as well as the integration of complementary semantic and multimodal cues.

	\section{Conclusion}
	In this paper, we rethink temporal modeling for AI-generated video detection from the perspective of visual correspondence. We reveal that strong local matching similarities in generated videos can coexist with ambiguous and weakly self-consistent correspondence. Based on this finding, we propose \vtc{}, which jointly models complementary correspondence properties across multiple temporal strides to capture discriminative forensic cues beyond matching similarity. We further introduce GenVideo-SN to facilitate reliable evaluation of temporal forensic evidence. Extensive experiments demonstrate that our method outperforms existing detectors in cross-generator generalization and degradation robustness while maintaining high computational efficiency.

	\FloatBarrier
	\bibliographystyle{IEEEtran}
	\bibliography{vtc_references}

	\twocolumn[{%
		\centering
		{\normalfont\Large\bfseries Supplementary Material\par}
		\vskip 1em
		{\normalfont\sffamily\Huge
			Beyond Similarity: Rethinking Temporal Modeling for
			AI-Generated Video Detection\par}
		\vskip 1.5em
		{\normalfont\sffamily\sublargesize
			Wei Shang, Zhiyuan Li, Jincheng Huang, Dongliang Zhu,
			and Shengfeng He, \textit{Senior Member, IEEE}\par}
		\vskip 1.5em
	}]
	
	\appendices
	In this supplementary material, we provide additional experimental results and analyses to complement the main manuscript. Appendix~A presents detailed evaluation protocols and quantitative comparisons under various potential detection shortcuts. Appendix~B further analyzes the classification performance of different detectors at a fixed decision threshold. Appendix~C examines the distributions of the four correspondence properties on AI-Artist to further validate our observations and investigate the complementary contributions of these properties. Appendix~D further examines correspondence properties in pretrained visual features without authenticity supervision.
	
	\section{Robustness to Detection Shortcuts}
	To examine whether the performance of \vtc{} relies on known detection shortcuts~\cite{motionbias,qualityshortcut,jpegbias}, we conduct controlled evaluations with respect to frame rate, duration, motion magnitude, perceptual quality, resolution, and JPEG encoding. For duration, motion magnitude, motion variation, and perceptual quality, we construct separate matched subsets of real and generated videos. For each generator collection, real and generated videos are paired within a relative difference of 10\% in the corresponding attribute, without replacement. Collections with at least 20 matched pairs are evaluated, and the results are averaged over 200 random pairings. All detectors are evaluated on the same inputs without retraining. Unless otherwise specified, the values in parentheses indicate percentage-point changes relative to the GenVideo-SN results in Table~2 of the main manuscript.

	\begin{table}[!b]
		\caption{Results with the released 3-FPS real test videos of GenVideo. Parentheses give the change from Table~2 of the main manuscript in percentage points.}
		\label{tab:framerate}
		\centering\small
		\setlength{\tabcolsep}{3pt}
		\begin{tabular}{lccc}
			\toprule
			Method & ACC & AP & AUROC\\
			\midrule
			MLEP (I) & 54.35 (+3.04) & 67.07 (+8.88) & 74.22 (+9.17)\\
			NPR (I) & 89.06 (+12.27) & 94.95 (+4.89) & 93.52 (+5.91)\\
			VIBAIGCD (I) & 62.88 ($-$1.85) & 76.60 (+0.46) & 75.29 ($-$0.41)\\
			AIDE (I) & 78.91 (+6.01) & 91.43 (+4.60) & 91.27 (+4.02)\\
			\midrule
			TALL (V) & 58.63 ($-$1.17) & 74.14 ($-$2.52) & 74.59 ($-$2.10)\\
			XCLIP (V) & 56.63 ($-$6.93) & 68.28 ($-$4.71) & 67.09 ($-$5.84)\\
			DeMamba (V) & 54.56 (+2.53) & 76.09 (+3.14) & 73.34 (+3.01)\\
			D3 (V) & \missing & 85.30 (+6.06) & 86.92 (+3.69)\\
			ReStraV (V) & 82.97 (+2.43) & 90.75 (+3.73) & 91.93 (+2.40)\\
			STALL (V) & \missing & 82.57 ($-$0.29) & 82.71 ($-$0.69)\\
			TSC-Net (V) & 76.58 ($-$0.93) & 81.44 ($-$4.80) & 87.44 ($-$1.49)\\
			VTC (V) & \textbf{89.82} (+4.79) & \textbf{95.90} (+1.08) & \textbf{95.93} (+1.47)\\
			\bottomrule
		\end{tabular}
	\end{table}
	
	\subsection{Frame Rate}
	To investigate the impact of frame rate on detection performance, we evaluate all detectors using the original 3-FPS real videos released in GenVideo. As shown in Table~\ref{tab:framerate}, changing the frame rate of real videos substantially affects several detectors. For instance, the AUROC of MLEP and NPR increases by 9.17 and 5.91 percentage points, respectively, while that of XCLIP decreases by 5.84 percentage points. In contrast, \vtc{} exhibits a relatively small AUROC variation of 1.47 percentage points and achieves the highest ACC, AP, and AUROC of 89.82\%, 95.90\%, and 95.93\%, respectively. These results highlight the importance of consistent video preprocessing for reliable evaluation and demonstrate that the detection advantage of \vtc{} is maintained under both evaluation protocols.
	Since the released real videos were also re-encoded, these performance differences reflect the combined effects of frame rate and video preprocessing.

	\begin{table}[!b]
		\caption{Results on duration-matched subsets of GenVideo-SN. Parentheses give the changes in percentage points relative to the original results on the same eight generator collections in Table~2 of the main manuscript.}
		\label{tab:duration}
		\centering\small
		\setlength{\tabcolsep}{3pt}
		\begin{tabular}{lccc}
			\toprule
			Method & ACC & AP & AUROC\\
			\midrule
			MLEP (I) & 51.36 (+0.09) & 59.70 (+1.38) & 65.25 ($-$0.38)\\
			NPR (I) & 72.35 ($-$4.06) & 89.82 (+0.46) & 86.52 ($-$0.14)\\
			VIBAIGCD (I) & 59.50 ($-$4.92) & 74.85 ($-$0.34) & 72.31 ($-$2.55)\\
			AIDE (I) & 66.38 ($-$5.51) & 82.61 ($-$2.32) & 83.66 ($-$1.73)\\
			\midrule
			TALL (V) & 54.15 ($-$4.64) & 74.32 ($-$0.64) & 71.96 ($-$2.53)\\
			XCLIP (V) & 63.11 ($-$1.45) & 76.71 ($-$1.68) & 75.05 ($-$1.54)\\
			DeMamba (V) & 51.14 ($-$1.19) & 73.49 ($-$4.87) & 71.99 ($-$3.52)\\
			D3 (V) & \missing & 69.34 ($-$8.64) & 71.10 ($-$10.90)\\
			ReStraV (V) & 64.22 ($-$14.45) & 72.22 ($-$13.96) & 72.32 ($-$16.14)\\
			STALL (V) & \missing & 79.77 ($-$2.74) & 80.02 ($-$2.93)\\
			TSC-Net (V) & 57.30 ($-$21.95) & 70.24 ($-$16.83) & 66.42 ($-$21.85)\\
			VTC (V) & \textbf{79.29} ($-$5.07) & \textbf{91.01} ($-$3.14) & \textbf{90.16} ($-$3.53)\\
			\bottomrule
		\end{tabular}
	\end{table}
	
	\subsection{Duration}
	Real videos in MSR-VTT are generally longer than generated videos, potentially introducing unintended temporal cues. To reduce this bias, we match real and generated videos according to the time span covered by the sampled frames, with eight of the ten generator collections satisfying the matching criterion. As shown in Table~\ref{tab:duration}, \vtc{} still achieves the highest ACC, AP, and AUROC of 79.29\%, 91.01\%, and 90.16\%, respectively, outperforming the strongest competing method by 3.64 percentage points in AUROC. Compared with the original results on the same eight generator collections, the AUROC of \vtc{} decreases by 3.53 percentage points, whereas ReStraV and TSC-Net exhibit substantially larger reductions of 16.14 and 21.85 percentage points, respectively. Although these changes may also reflect differences in the composition of the matched subsets, the superior performance of \vtc{} suggests that its detection capability extends beyond differences in temporal duration.

	\begin{table*}[!t]
		\caption{Results on GenVideo-SN subsets matched in motion, motion variation, or perceptual quality.}
		\label{tab:shortcuts}
		\centering
		\begin{tabular}{lccccccccc}
			\toprule
			& \multicolumn{3}{c}{Motion} & \multicolumn{3}{c}{Motion variation} & \multicolumn{3}{c}{Perceptual quality}\\
			\cmidrule(lr){2-4}\cmidrule(lr){5-7}\cmidrule(lr){8-10}
			Method & ACC & AP & AUROC & ACC & AP & AUROC & ACC & AP & AUROC\\
			\midrule
			MLEP (I) & 51.34 & 58.05 & 65.13 & 51.53 & 57.60 & 64.15 & 52.28 & 60.51 & 67.35\\
			NPR (I) & 75.67 & 90.75 & 87.86 & 75.17 & 90.42 & 87.58 & 72.73 & 88.61 & 85.25\\
			VIBAIGCD (I) & 65.45 & 76.22 & 76.25 & 64.76 & 74.51 & 75.29 & 63.45 & 74.37 & 73.85\\
			AIDE (I) & 71.13 & 86.12 & 86.73 & 71.32 & 85.67 & 86.56 & 69.62 & 84.24 & 84.91\\
			\midrule
			TALL (V) & 60.01 & 77.75 & 77.20 & 59.18 & 77.75 & 76.92 & 57.72 & 73.22 & 73.34\\
			XCLIP (V) & 62.95 & 72.30 & 72.13 & 62.07 & 71.85 & 71.45 & 58.90 & 69.57 & 68.28\\
			DeMamba (V) & 52.54 & 72.40 & 69.86 & 51.31 & 71.05 & 68.72 & 48.19 & 69.14 & 65.03\\
			D3 (V) & \missing & 75.72 & 79.38 & \missing & 67.19 & 70.51 & \missing & 76.55 & 80.65\\
			ReStraV (V) & 75.70 & 81.57 & 84.90 & 69.48 & 73.39 & 76.61 & 79.08 & 85.08 & 87.20\\
			STALL (V) & \missing & 80.91 & 81.31 & \missing & 79.70 & 81.72 & \missing & 81.09 & 82.12\\
			TSC-Net (V) & 73.22 & 80.80 & 85.00 & 71.59 & 78.26 & 82.24 & 75.92 & 84.47 & 87.56\\
			VTC (V) & \textbf{82.14} & \textbf{93.71} & \textbf{93.15} & \textbf{79.14} & \textbf{91.71} & \textbf{91.29} & \textbf{81.59} & \textbf{92.87} & \textbf{92.48}\\
			\bottomrule
		\end{tabular}
	\end{table*}
	
	\subsection{Motion and Perceptual Quality}
	Following~\cite{motionbias}, we compute the mean absolute gray-level difference between consecutive sampled frames. The mean and standard deviation of these differences characterize the overall motion magnitude (Motion) and its temporal variation (Motion Variation), respectively. Following~\cite{qualityshortcut}, we measure perceptual quality using the overall DOVER score, which considers both the technical and aesthetic quality of a video.
	
	As shown in Table~\ref{tab:shortcuts}, \vtc{} achieves the best performance across all three controlled settings, with AUROCs of 93.15\%, 91.29\%, and 92.48\%, respectively. Under motion magnitude and motion variation matching, \vtc{} outperforms the strongest competing methods by 5.29 and 3.71 percentage points in AUROC, respectively. 
	While the two motion statistics describe how much visual content changes across frames, \vtc{} explicitly models the matching strength, ambiguity, and bidirectional consistency of local visual tokens.
	Its superior performance under these controlled settings suggests that visual correspondence provides discriminative information beyond these simple motion statistics. Similarly, under perceptual quality matching, \vtc{} outperforms the second-best method by 4.92 percentage points in AUROC, indicating that its detection capability is not merely attributable to differences in visual quality.

	\subsection{Resolution and JPEG Encoding}
	To control resolution differences between real and generated videos, we rescale all frames to approximately $49{,}152$ pixels while preserving their aspect ratios, using area interpolation for downsampling and bicubic interpolation for upsampling. As shown in Table~\ref{tab:resolution}, \vtc{} achieves the highest ACC, AP, and AUROC of 87.08\%, 95.42\%, and 95.29\%, respectively. Compared with the original inputs, the AUROC of \vtc{} increases slightly by 0.83 percentage points, whereas MLEP and XCLIP exhibit substantial reductions of 19.71 and 11.13 percentage points, respectively. These results suggest that the correspondence properties modeled by \vtc{} remain discriminative when real and generated videos are rescaled to comparable spatial resolutions.
	
	\begin{table}[!ht]
		\caption{Results on GenVideo-SN with all frames rescaled to a common pixel count.}
		\label{tab:resolution}
		\centering\small
		\setlength{\tabcolsep}{3pt}
		\begin{tabular}{lccc}
			\toprule
			Method & ACC & AP & AUROC\\
			\midrule
			MLEP (I) & 50.58 ($-$0.73) & 48.95 ($-$9.24) & 45.34 ($-$19.71)\\
			NPR (I) & 70.90 ($-$5.89) & 86.41 ($-$3.65) & 84.92 ($-$2.69)\\
			VIBAIGCD (I) & 62.59 ($-$2.14) & 78.83 (+2.69) & 78.39 (+2.69)\\
			AIDE (I) & 53.72 ($-$19.18) & 93.50 (+6.67) & 93.34 (+6.09)\\
			\midrule
			TALL (V) & 57.95 ($-$1.85) & 72.45 ($-$4.21) & 73.01 ($-$3.68)\\
			XCLIP (V) & 52.07 ($-$11.49) & 62.29 ($-$10.70) & 61.80 ($-$11.13)\\
			DeMamba (V) & 51.80 ($-$0.23) & 74.01 (+1.06) & 72.49 (+2.16)\\
			D3 (V) & \missing & 80.82 (+1.58) & 83.63 (+0.40)\\
			ReStraV (V) & 80.25 ($-$0.29) & 86.87 ($-$0.15) & 89.29 ($-$0.24)\\
			STALL (V) & \missing & 81.26 ($-$1.60) & 82.52 ($-$0.88)\\
			TSC-Net (V) & 77.01 ($-$0.50) & 85.00 ($-$1.24) & 87.72 ($-$1.21)\\
			VTC (V) & \textbf{87.08} (+2.05) & \textbf{95.42} (+0.60) & \textbf{95.29} (+0.83)\\
			\bottomrule
		\end{tabular}
	\end{table}
	
	\begin{table*}[!t]
		\caption{Results on GenVideo-SN under three JPEG encoding orders~\cite{motionbias}.}
		\label{tab:jpegorder}
		\centering\footnotesize
		\setlength{\tabcolsep}{1.2pt}
		\begin{tabular}{@{}lccccccccc@{}}
			\toprule
			& \multicolumn{3}{c}{JPEG before resizing} & \multicolumn{3}{c}{No additional JPEG} & \multicolumn{3}{c}{JPEG after resizing}\\
			\cmidrule(lr){2-4}\cmidrule(lr){5-7}\cmidrule(lr){8-10}
			Method & ACC & AP & AUROC & ACC & AP & AUROC & ACC & AP & AUROC\\
			\midrule
			MLEP (I) & 66.90 (+15.59) & 72.52 (+14.33) & 72.49 (+7.44) & 66.16 (+14.85) & 76.80 (+18.61) & 76.64 (+11.59) & 60.25 (+8.94) & 67.81 (+9.62) & 68.57 (+3.52)\\
			NPR (I) & 61.42 ($-$15.37) & 96.24 (+6.18) & 95.17 (+7.56) & 62.66 ($-$14.13) & 96.28 (+6.22) & 95.46 (+7.85) & 58.32 ($-$18.47) & 83.12 ($-$6.94) & 81.02 ($-$6.59)\\
			VIBAIGCD (I) & 63.18 ($-$1.55) & 79.74 (+3.60) & 79.24 (+3.54) & 64.25 ($-$0.48) & 79.90 (+3.76) & 79.53 (+3.83) & 62.76 ($-$1.97) & 80.23 (+4.09) & 80.06 (+4.36)\\
			AIDE (I) & 52.30 ($-$20.60) & 91.78 (+4.95) & 93.10 (+5.85) & 52.41 ($-$20.49) & 92.51 (+5.68) & 93.50 (+6.25) & 56.47 ($-$16.43) & 94.56 (+7.73) & 94.78 (+7.53)\\
			\midrule
			TALL (V) & 60.44 (+0.64) & 84.98 (+8.32) & 85.84 (+9.15) & 62.25 (+2.45) & 85.33 (+8.67) & 86.37 (+9.68) & 58.60 ($-$1.20) & 82.60 (+5.94) & 83.24 (+6.55)\\
			XCLIP (V) & 59.20 ($-$4.36) & 85.51 (+12.52) & 86.71 (+13.78) & 68.26 (+4.70) & 92.74 (+19.75) & 92.97 (+20.04) & 57.07 ($-$6.49) & 87.77 (+14.78) & 88.71 (+15.78)\\
			DeMamba (V) & 53.60 (+1.57) & 87.33 (+14.38) & 87.30 (+16.97) & 57.89 (+5.86) & 91.85 (+18.90) & 91.99 (+21.66) & 53.95 (+1.92) & 88.39 (+15.44) & 88.55 (+18.22)\\
			D3 (V) & \missing & 81.01 (+1.77) & 83.65 (+0.42) & \missing & 81.86 (+2.62) & 83.98 (+0.75) & \missing & 82.05 (+2.81) & 84.04 (+0.81)\\
			ReStraV (V) & 79.02 ($-$1.52) & 85.67 ($-$1.35) & 88.72 ($-$0.81) & 79.12 ($-$1.42) & 85.95 ($-$1.07) & 88.79 ($-$0.74) & 79.62 ($-$0.92) & 86.40 ($-$0.62) & 89.00 ($-$0.53)\\
			STALL (V) & \missing & 80.18 ($-$2.68) & 81.37 ($-$2.03) & \missing & 80.58 ($-$2.28) & 81.74 ($-$1.66) & \missing & 80.41 ($-$2.45) & 82.03 ($-$1.37)\\
			TSC-Net (V) & 76.69 ($-$0.82) & 84.87 ($-$1.37) & 87.59 ($-$1.34) & 76.60 ($-$0.91) & 84.91 ($-$1.33) & 87.71 ($-$1.22) & 76.53 ($-$0.98) & 84.91 ($-$1.33) & 87.65 ($-$1.28)\\
			VTC (V) & \textbf{88.55} (+3.52) & \textbf{97.97} (+3.15) & \textbf{97.98} (+3.52) & \textbf{88.08} (+3.05) & \textbf{97.87} (+3.05) & \textbf{97.90} (+3.44) & \textbf{88.60} (+3.57) & \textbf{97.74} (+2.92) & \textbf{97.78} (+3.32)\\
			\bottomrule
		\end{tabular}
	\end{table*}
	
	Following~\cite{motionbias}, we further resize all frames to $298\times224$ and evaluate three preprocessing pipelines: applying JPEG compression with a quality factor of 95 before resizing, after resizing, or without additional JPEG compression. The same pipeline is applied to both real and generated videos. As shown in Table~\ref{tab:jpegorder}, \vtc{} consistently ranks first on all three metrics, with AUROCs ranging from 97.78\% to 97.98\%. The AUROC variation of \vtc{} across the three pipelines is only 0.20 percentage points, compared with 14.44 percentage points for NPR. Moreover, even without additional JPEG compression, \vtc{} achieves an AUROC of 97.90\%, indicating that its detection advantage does not rely on introducing additional compression artifacts. This suggests that, compared with detectors relying on low-level spatial artifacts, correspondence-based modeling can provide more stable forensic cues under different resizing and compression pipelines.

	Overall, \vtc{} achieves the best performance across all controlled evaluations. Its AUROC ranges from 90.16\% to 97.98\%, despite controlling various potential detection shortcuts. These results further support the effectiveness and robustness of visual correspondence as forensic evidence beyond differences in frame rate, duration, motion, perceptual quality, resolution, and compression.
	
	\begin{figure*}[!b]
		\centering
		\includegraphics[width=\textwidth]{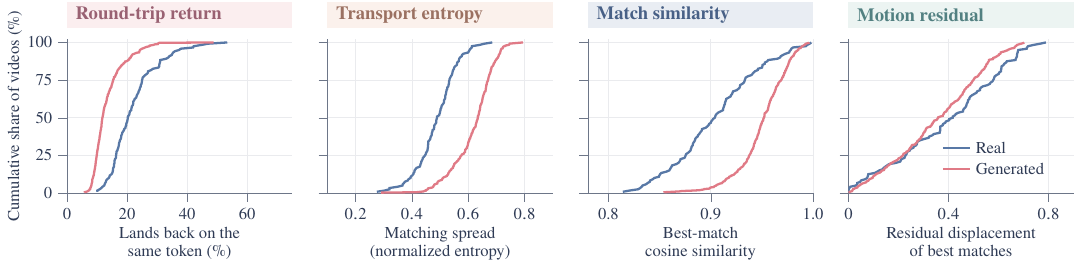}
		\caption{Cumulative distributions of the four correspondence properties over the AI-Artist test videos, with the same statistics and axis ranges as Fig.~8 of the main manuscript.}
		\label{fig:extraproperties}
	\end{figure*}
	
	\section{Analysis of Threshold-Dependent Metrics}
	\label{sec:thresholdappendix}
	\begin{table}[!ht]
		\caption{Mean ACC, TPR, and FPR (\%) at the threshold of 0.5. The highest ACC and TPR and the lowest FPR are in bold.}
		\label{tab:threshold}
		\centering\small
		\setlength{\tabcolsep}{3pt}
		\begin{tabular}{lcccccc}
			\toprule
			& \multicolumn{3}{c}{GenVideo-SN} & \multicolumn{3}{c}{AI-Artist}\\
			\cmidrule(lr){2-4}\cmidrule(lr){5-7}
			Method & ACC & TPR & FPR & ACC & TPR & FPR\\
			\midrule
			MLEP (I) & 51.31 & 15.49 & 12.87 & 55.98 & 31.72 & 19.76\\
			NPR (I) & 76.79 & 86.42 & 32.84 & 69.71 & 70.21 & 30.78\\
			VIBAIGCD (I) & 64.73 & 84.31 & 54.85 & 61.14 & 79.21 & 56.93\\
			AIDE (I) & 72.90 & 90.52 & 44.72 & 63.49 & 75.69 & 48.71\\
			\midrule
			TALL (V) & 59.80 & 90.71 & 71.11 & 62.85 & \textbf{93.52} & 67.82\\
			XCLIP (V) & 63.56 & 76.66 & 49.53 & 47.32 & 40.16 & 45.52\\
			DeMamba (V) & 52.03 & 85.01 & 80.95 & 25.40 & 42.07 & 91.27\\
			ReStraV (V) & 80.54 & 74.60 & 13.51 & 69.65 & 51.42 & 12.12\\
			TSC-Net (V) & 77.51 & 61.04 & \textbf{6.03} & 62.45 & 25.63 & \textbf{0.73}\\
			VTC (V) & \textbf{85.03} & \textbf{91.90} & 21.84 & \textbf{84.59} & 92.70 & 23.52\\
			\bottomrule
		\end{tabular}
	\end{table}
	
	Table~\ref{tab:threshold} reports the mean ACC, TPR, and FPR at a fixed decision threshold of 0.5, complementing Tables~2 and 3 of the main manuscript. While AUROC measures how well a detector distinguishes real and generated videos across different thresholds, its classification performance at a fixed threshold is also important for practical applications.
	
	On AI-Artist, TSC-Net achieves a relatively high mean AUROC of 92.53\%, but achieves a mean TPR of only 25.63\% at the fixed threshold, despite its low FPR of 0.73\%. ReStraV exhibits a similar tendency, with a TPR of 51.42\% and an FPR of 12.12\%. Conversely, TALL achieves a high TPR of 93.52\%, but also exhibits a high mean FPR of 67.82\%. These results show that a high AUROC or TPR alone does not necessarily translate into reliable classification.
	
	In contrast, \vtc{} achieves TPRs of 91.90\% and 92.70\% on GenVideo-SN and AI-Artist, respectively, with corresponding FPRs of 21.84\% and 23.52\%. Although \vtc{} does not achieve the lowest FPR, it provides a better overall balance between detecting generated videos and correctly recognizing real videos, resulting in the highest mean ACC on both benchmarks. These results demonstrate that the strong discriminative capability of \vtc{} translates into effective classification without generator-specific threshold adjustment.

	\section{Correspondence Properties on AI-Artist}
	\label{sec:propertyappendix}
	Fig.~\ref{fig:extraproperties} presents the distributions of the four correspondence properties on AI-Artist, following the same statistical procedure as Fig.~8 of the main manuscript. Similar to the observations on GenVideo-SN, generated videos tend to exhibit higher match similarity and transport entropy, but lower round-trip return than real videos. These consistent observations across the two benchmarks suggest that the discrepancy between matching strength and bidirectional consistency remains informative for detecting videos produced by recent high-fidelity generators.
	
	Interestingly, motion residual exhibits a greater overlap between real and generated videos on AI-Artist. This is consistent with the ablation results in Table~5 of the main manuscript, where incorporating motion residual improves AUROC by only 0.07 percentage points on AI-Artist, compared with the improvements of 1.58 and 2.64 percentage points obtained by incorporating transport entropy and match similarity, respectively. This suggests that the discriminative capability of individual correspondence properties may vary across datasets. By jointly modeling these properties, \vtc{} can exploit their complementary information rather than relying on a single correspondence property for detection.
	
	\section{Correspondence in Pretrained Features}
	\label{sec:pretrainedproperties}
	
	To further investigate the relationship between matching similarity and correspondence reliability, we extract visual tokens using a frozen ImageNet-pretrained MobileNetV3-Small backbone without authenticity supervision and compute the correspondence properties on GenVideo-SN.
	
\begin{figure}[!t]
		\centering
		\includegraphics[width=\columnwidth]{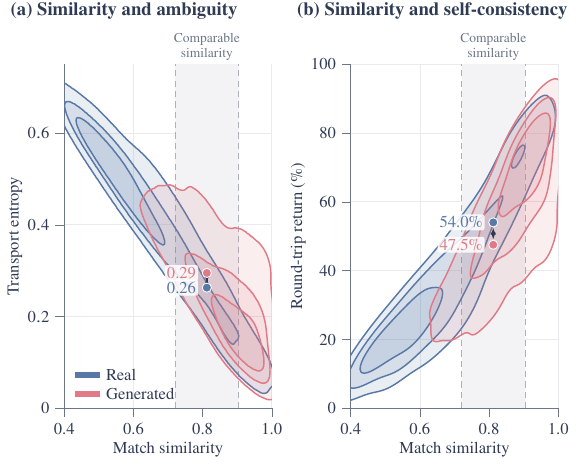}
		\caption{Joint distributions of match similarity with transport entropy (a) and round-trip return (b) on GenVideo-SN using frozen ImageNet-pretrained MobileNetV3-Small features. The gray band (0.721--0.904) represents the overlap between the 10th--90th percentile intervals of the real and generated similarity distributions. Within this band, real and generated videos are paired by match similarity without replacement. The dots at the band center indicate the group medians of entropy or return for the matched videos.}
		\label{fig:frozenimagenet}
	\end{figure}

	As shown in Fig.~\ref{fig:frozenimagenet}, generated videos generally exhibit higher match similarity. Interestingly, under matched similarity, generated videos exhibit a higher median transport entropy (0.29 vs.\ 0.26) and a lower median round-trip return (47.5\% vs.\ 54.0\%) than real videos. These observations further support the finding in Fig.~1 of the main manuscript that comparable matching strengths can conceal differences in matching ambiguity and bidirectional consistency.
	
	\newpage
	\makeatletter\setlength{\@fptop}{0pt}\makeatother

\end{document}